# Do age effects in child language replicate across corpora? A study of five English CHILDES corpora, with a neural MLU norm trained on replicated or pooled data

Emma Al Kubaisi

*Stockholm University, Stockholm, Sweden*

**Correspondence:** Emma Al Kubaisi, emma.alkubaisi@gmail.com

**Running head:** Do age effects replicate across CHILDES corpora?

**Code:** https://github.com/emmaalkubaisi-star/childes-age-effects

**Reporting guideline:** TRIPOD+AI (Collins et al., 2024).

# Abstract

**Background.** Age norms for child language are often built by pooling transcripts from many corpora of the Child Language Data Exchange System (CHILDES), and some artificial intelligence (AI) models of child language are trained the same way. Pooling assumes that a measure changes with age in the same way in every corpus. This study tests that assumption, and then tests whether pooling changes the age norm that a neural network learns.

**Methods.** Ten measures (mean length of utterance [MLU] in morphemes, number of different words, and the rates of eight grammatical forms) were computed from 1,033 samples of 158 typically developing children aged 1;05–5;07 in five English corpora. Research question 1 (RQ1) tested whether each measure changed with age within each corpus (Spearman correlation in the cross-sectional corpora, repeated-measures correlation in the longitudinal corpora). RQ2 compared three pairs of corpora at their shared ages with mixed models and equivalence tests. RQ3 trained the same neural network twice to predict the expected MLU and its standard deviation (SD) from age: once on the replicated-MLU pair (648 samples, 56 children) and once on the pooled comparison database of the CHILDES program KIDEVAL (1,258 files, 32 corpora), each with tuning through leave-one-child-out cross-validation and subsequent recalibration. Both networks were evaluated on 656 synthetic children (age–MLU pairs) whose level was set by two rules based on Miller and Chapman (1981): the Brown stage expected at each age, and their age norm for the mean and SD of MLU. They were then tested on 422 real samples from four typically developing test corpora, none of which was used in training.

**Results.** In RQ1, 29 of 50 tests were significant after Benjamini–Hochberg correction. Within children, 8 of 10 measures rose with age in all three longitudinal corpora; between children, 5 of 10 measures changed with age in Garvey and none in Gleason. In RQ2, at the planned margin of ±0.2 SD, no measure replicated in any pair (6 not replicated, 15 inconclusive, 9 with no age effect). MLU replicated between Manchester and Champaign by a ±6-month band test and clearly differed between Gleason and Garvey. In RQ3, on the synthetic children, the network trained on the replicated pair gave the same level as the rules to 69% (Brown's stages) and 87% (Miller and Chapman's norm) of them; the network trained on the pooled database did so for only 25% and 40%. The pooled network's own norm jumped: its expected MLU rose by 0.79 morphemes from 2;06 to 2;09, more than twice the growth in Miller and Chapman's norm (0.31), at the ages where its training files switched to other corpora. On the 422 real samples, the two networks put 67 (15.9%) in different groups (very low, low, typical, high or very high), and 70 (16.6%) when both used the same version of the network.

**Conclusions.** Age effects were seldom shown to replicate across the five tested corpora. A norm learned from pooled corpora changed with the corpora that happened to be in its training data at each age, not only with age. Corpora should be checked for replication before they are pooled into norms or AI training data.

# 1. Introduction

## 1.1 Background

Language samples are a common way to follow how a child's language grows. A child is recorded, then the recording is transcribed, and measures are counted from the transcript. The best-known measure is the mean length of utterance in morphemes (MLU). Brown (1973, as cited in Miller & Chapman, 1981, p. 154) used MLU as an index of grammatical development and divided it into five stages. In 123 children aged 17 to 59 months, MLU correlated with age at $r = 0.88$ (Miller & Chapman, 1981, p. 154). The relationship between age and MLU is not equally strong at every developmental level. Among children of a similar level, age predicts MLU less well once MLU passes about 2.0 to 2.5 (Klee & Fitzgerald, 1985, pp. 257–258; Rondal et al., 1987, p. 438), and the link between MLU and grammatical complexity weakens above an MLU of about 3.0 (Scarborough et al., 1991, p. 23). Grammatical morphemes such as the progressive -ing, the plural -s and the past tense tend to be acquired in a relatively predictable developmental sequence (de Villiers & de Villiers, 1973, p. 271).

Many of these measures are now computed automatically on transcripts from the Child Language Data Exchange System (CHILDES) archive (MacWhinney, 2000). KIDEVAL, a program in the CHILDES software CLAN (Computerized Language Analysis), compares one transcript with comparison files from many CHILDES corpora, grouped in 6-month age bands (Garbarino et al., 2020, p. 505; MacWhinney, 2026, section 8.7.3): over 2,000 files, according to MacWhinney and Bernstein Ratner (2022, p. 1183). In the version used here (CLAN 30-Oct-2026), the comparison can be limited by activity (toy play or narrative), sex and age range, but not by the corpus a file comes from. Psychometric studies also pool many corpora: a study of the Index of Productive Syntax started from 1,872 files from 24 corpora (Yang et al., 2022, p. 242), one of Developmental Sentence Scoring from 1,574 files (Bernstein Ratner et al., 2026, p. 154), and a growth model of one of Brown's morphemes was fitted to 1,084 children from 23 corpora (Strazzeri et al., 2025, p. 607). Some of these authors name the risk. Yang et al. (2022, p. 251) note that children from one project may share features of how their samples were collected, such as the toys used. The data would then be nested within projects and need a multilevel model, but they used a single-level model. Bernstein Ratner et al. (2026, p. 155) say their pooled analysis is "not necessarily the most optimal approach", because studies with different designs were combined; the play materials also "differed across studies" (Bernstein Ratner et al., 2026, p. 154). Yang et al. did not test the risk, and Bernstein Ratner et al. checked their results in only two longitudinal studies.

Pooling treats the corpora as comparable, as if each measure changed with age in the same way in every corpus. There are reasons to doubt this, because language measures change with the situation. MLU is "sensitive to contextual variables" such as the kind of interaction, the partner and the materials (Miller & Chapman, 1981, p. 158). In school-age children, the task changed MLU more than age did (Potratz et al., 2022, p. 1094). The rates of grammatical forms "may differ widely" between two samples of the same child a few days apart (Tommerdahl & Kilpatrick, 2013, p. 179). CHILDES corpora differ in exactly such things, because they were made "by different people, at different times, and for different purposes" (Gowenlock et al., 2026, p. 2). These studies show that measures vary within single studies. Between corpora, Fromm et al. (2026, p. 2) compared two adult corpora in TalkBank that researchers have begun to combine. Their control groups differed in five of six language measures, MLU among them, and their groups with mild cognitive impairment in one (Fromm et al., 2026, p. 4), and the authors advise care when combining the two corpora (Fromm et al., 2026, p. 5). None of these studies shows whether a measure's relationship with age is the same in different corpora. The closest related work examined what makes findings in language acquisition research replicate, using 12 meta-analyses that collect the effects study by study (Bergmann et al., 2018, p. 1996). To the author's knowledge, no study has tested, measure by measure, whether age effects replicate across CHILDES corpora.

The question also matters for artificial intelligence (AI) models of child language. Models that estimate a child's level from transcripts have been trained on few children: 7 (Sahakian & Snyder, 2012, p. 97), 14 (Lubetich & Sagae, 2014, p. 2153) and 16 children from 10 corpora (Sagae, 2021, p. 8), and their scores are "dependent on the dataset used for training" (Sagae, 2021, p. 9). Bang et al. (2025, p. 24130) name contradictory training data as one source of hallucination in language models; with conflicting information, "the model may become confused or misled" (Bang et al., 2025, p. 24142). If CHILDES corpora do not replicate, pooled CHILDES data are contradictory in a way that might confuse an AI model trained on them. The same has been seen with other kinds of data. Speech emotion recognisers did worse when tested on another corpus than on their own (Schuller et al., 2010, p. 119). A pneumonia detector trained on chest X-rays pooled from two hospital systems did worse at a third hospital system, and deep-learning models could tell which hospital system an X-ray came from (Zech et al., 2018, pp. 1–2).

## 1.2 Objectives

This study asks three research questions (RQ1–RQ3) about five English CHILDES corpora:

- **RQ1:** Which measures change with age within each corpus?
- **RQ2:** When two corpora differ mainly in one or two named factors, do their age effects replicate at the ages they share? If not, do they differ in level or in rate of change?
- **RQ3:** When the same AI learns an MLU norm from corpora that replicate and from pooled corpora, which norm agrees better with the reference values of Miller and Chapman (1981), and how many children's language samples move to another group (very low, low, typical, high or very high)?

RQ1 is exploratory. RQ2 is the replication analysis. RQ3 builds on RQ2: it uses the pair of corpora in which MLU replicated (section 2.7).

# 2. Methods

## 2.1 Study design and reporting

This study uses transcripts that are freely available in CHILDES; no new children were recorded. RQ3 is reported following the TRIPOD+AI statement, the guideline for Transparent Reporting of a multivariable prediction model for Individual Prognosis Or Diagnosis, updated for artificial intelligence (Collins et al., 2024).

## 2.2 Data sources

**Corpora for RQ1 and RQ2.** Five English CHILDES corpora of typically developing children were used (Table 1): Manchester (Theakston et al., 2001) and Wells (Wells & French, 1980; Wells, 1981) from the UK, and Champaign (Hadley et al., 2014), Gleason (Masur & Gleason, 1980) and Garvey (Garvey & Hogan, 1973) from the US. Manchester, Wells and Champaign are longitudinal: the same children were recorded many times. Gleason and Garvey are cross-sectional: each child was recorded at about one age. The original studies were published between 1973 and 2014.

The corpora form three pairs for RQ2 (section 2.6): pair A is Manchester and Wells, pair B is Gleason and Garvey, and pair C is Manchester and Champaign. Each pair was chosen to differ mainly in one or two named factors: pair A in recording situation and decade, pair B in conversation partner, and pair C in country and place. So that each pair differs mainly in these factors, only the parent sessions of Champaign (257 examiner sessions left out) and only the lab sessions of Gleason (23 dinner recordings left out) were used. Each pair was compared only at its shared ages, the ages that both corpora cover (Table 1): pair A at 1;08–3;00 (years;months), pair B at 2;10–5;02 and pair C at 1;09–3;00.

**Table 1.** The five corpora of RQ1 and RQ2. A sample is one target child in one file; each Garvey file records two children. Used = at least 50 usable utterances and a known age. Ages are years;months. Shared ages (RQ2) = the ages that both corpora of a pair cover; Manchester is in pairs A and C.

| Corpus | Country | Design | Setting and partner | Files | Children (used) | Samples (used) | Ages (RQ1) | RQ1 test | Shared ages (RQ2) |
| --- | --- | --- | --- | --- | --- | --- | --- | --- | --- |
| Manchester | UK | Longitudinal | Home, toy play with the mother | 408 | 12 (12) | 408 (408) | 1;08–3;00 | rmcorr | A: 1;08–3;00<br>C: 1;09–3;00 |
| Wells | UK | Longitudinal | Home, everyday family life | 296 | 32 (31) | 296 (243) | 1;05–5;00 | rmcorr | A: 1;08–3;00 |
| Champaign | US | Longitudinal | Lab playroom, play with the mother | 258 | 44 (44) | 258 (252) | 1;09–3;01 | rmcorr | C: 1;09–3;00 |
| Gleason | US | Cross-sectional | Lab playroom, play with the mother and with the father | 47 | 24 (24) | 47 (46) | 2;01–5;02 | Spearman | B: 2;10–5;02 |
| Garvey | US | Cross-sectional | Lab playroom, play with another child | 45 | 47 (47) | 90 (84) | 2;10–5;07 | Spearman | B: 2;10–5;02 |
| Total | | | | 1,054 | 159 (158) | 1,099 (1,033) | 1;05–5;07 | | |

**Morphological tagging.** All measures come from the %mor tier, the line under each utterance that gives every word's word class, root and grammatical features, so every file must be tagged in the same way. The CLAN team re-tagged the five corpora with Batchalign (Liu et al., 2023), which assigns the tags with the Stanza tagger (Qi et al., 2020). How the tagging was reviewed and checked is described in Supplement A.

**Development and test data for RQ3.** The two training sets are pair C of RQ2 (Manchester and Champaign) at its shared ages, 1;09 to 3;00 (648 samples, 56 children), and KIDEVAL's comparison database at the same whole months (the file engu_toyplay_db.cut, which comes with CLAN): 1,258 files of 436 typically developing children from 32 corpora, almost all North American; 29 files come from the Conti-Ramsden corpora of British children. Four typically developing test corpora were used for evaluation (Table 2): Belfast (Wilson & Henry, 1998), Howe (Howe, 1981), MPI-EVA-Manchester (Lieven et al., 2009) and Tommerdahl (Tommerdahl & Kilpatrick, 2013). They are in neither training set and lie inside the training ages. How the database was checked and how the test files were chosen is described in Supplement D (Supplementary Table D6).

**Table 2.** The four test corpora of RQ3, after the selection rules. Descriptions are from each corpus page on TalkBank.

| Corpus | Country | Recording | Ages used | Samples | Children |
| --- | --- | --- | --- | --- | --- |
| Belfast | UK | Home visits, talk with an adult, with toys | 2;00–3;00 | 24 | 4 |
| Howe | UK | Free play with the mother at home | 2;00 | 16 | 16 |
| MPI-EVA-Manchester | UK | Mostly play with the mother at home | 2;00–3;00 | 362 | 2 |
| Tommerdahl | UK | Play with a parent or grandparent in a playroom | 2;05–2;11 | 20 | 10 |
| All | | | | 422 | 32 |

## 2.3 Samples and eligibility

The unit of analysis is the sample: the speech of one target child in one file. Only the speakers marked Target_Child count. A child is identified by corpus and name, and children are reported only as codes, as the TalkBank Code of Ethics asks (TalkBank, n.d.-a).

An utterance is usable when it is a main-tier line of the target child with no unclear or untranscribed speech (xxx, yyy or www), at least one spoken word, and a %mor tier with at least one word. Words that the transcriber marked as repeated or corrected ([/] or [//]) have no %mor tag and are not counted (Supplement A). A sample is used when it has at least 50 usable utterances, the minimum KIDEVAL also uses, and a known age. The number of different words (NDW) and the eight grammatical forms also need at least 100 words. The test samples of RQ3 follow the same rules.

Every eligible sample of the five corpora was used, and no values were imputed. In Wells, the 50-utterance minimum left out many of the youngest samples: 25 of the 67 samples at 1;06–1;11. Their median MLU was 1.29, against 1.53 in the samples kept at those ages. They were not used in RQ1 or RQ2, only in a sensitivity check (section 2.6). Six ages in the file headers were copying mistakes; each was checked against a second source and corrected, without changing the files (Supplementary Table A1). Two other files were removed: a Gleason session transcribed by automatic speech recognition, in which child and adult speech cannot be separated, and a Wells file with no recording date and an MLU that does not fit its stated age.

## 2.4 Measures

All ten measures are counted from the %mor tier of the usable utterances, by the study's own program. Full counting rules are in Supplementary Table A2.

- **MLU:** morphemes per usable utterance. Each word counts 1; a regular ending adds 1 when the child says it (plural -s, past -ed, 3rd person -s, -ing, -er, -est); clitics such as 's and n't are counted as words of their own; irregular forms count 1.
- **NDW:** the number of different word roots in the first 100 words of the sample.
- **Eight grammatical forms,** each as uses per 100 words: plural -s, possessive 's, progressive -ing, past tense, 3rd person -s, articles, copula be, and auxiliaries (be helping another verb, and have, do and the modals, also in short answers such as yes I do). As in MLU, an ending that the child did not say, written in brackets as in dog(s), walk(ed) or go(ing), does not count. An -ing said without its g, written goin(g), does count, because the child said part of the ending. When a child's two sessions are combined (section 2.5), a form's rate is all the child's uses ÷ all the child's words × 100.

In studies of Brown's morphemes, each form is scored as the share of obligatory contexts (places where an adult would have to use the form) in which the child uses it (de Villiers & de Villiers, 1973, p. 268). Here the forms are counted as rates of use instead: a rate shows how often a child uses a form, not whether the child uses it correctly. MLU, too, is counted by different rules in different studies: Miller and Chapman (1981, p. 156) followed Brown's rules with a few changes, and KIDEVAL takes its MLU from CLAN's MLU program, which has its own rules (MacWhinney, 2026, sections 7.21 and 8.7.1).

To check this study's morpheme count, its MLU was compared with KIDEVAL's, run by hand in CLAN on every file of the five corpora. Over all 1,033 samples used, the two MLUs differ by 0.020 morphemes per utterance on average (0.016 to 0.046 per corpus), and by at most 0.204 in a single sample. Both count the same utterances in 975 samples.

## 2.5 RQ1: age effects within each corpus

Each corpus was tested on its own, with a test that fits its design. In the cross-sectional corpora (Gleason, Garvey), most children were recorded twice at about the same age (22 of 24 children in Gleason, 37 of 47 children in Garvey): in Gleason once with the mother and once with the father, and in Garvey in two play sessions, each with a different child. The test was Spearman's correlation on one row per child, using the child's mean age and mean value over its two sessions (or its age and value when there is only one session). The p-value comes from 100,000 random shuffles, and the 95% confidence interval (CI) of rho from Fisher's z with the standard error of Bonett and Wright (2000, p. 24).

For the longitudinal corpora (Champaign, Manchester, Wells), the test was the repeated-measures correlation (rmcorr). It asks whether the same child scores higher as the child grows older: it takes away each child's own average and fits one slope shared by all children (Bakdash & Marusich, 2017, p. 1). Children with only one sample show no change and were left out.

rmcorr's own p-value treats every recording as new, independent evidence (degrees of freedom $N(k - 1) - 1$; Bakdash & Marusich, 2017, p. 7). In this study, that was not the case. In 17 of the 30 rmcorr tests, a child's neighbouring recordings went up and down together, and in 5 of the other 13 tests the children grew at clearly different rates. Both make rmcorr's own p-value too small. Therefore r and the slope were taken from rmcorr, but the p-value and the 95% CI of the slope from a wild cluster bootstrap, which counts each child, not each recording, as one unit (Cameron et al., 2008). No CI is given for r, because rmcorr's own CI is too narrow for the same reason. In Manchester, with 12 children, all 4,096 possible new data sets were used in the wild cluster bootstrap; in Champaign and Wells, 99,999 random ones were used. The 95% CI of the slope was found by test inversion of the same bootstrap test (Roodman et al., 2019): the test was repeated for other possible slopes, and the CI holds every slope that it does not reject at the 5% level. So the CI excludes 0 whenever p is below 0.05. The bootstrap needs enough children: a test was run only with at least 10 effective children (the number of children, with each child weighted by how many recordings it has and how widely these spread in age), which all 30 rmcorr tests had.

With 50 tests (10 measures × 5 corpora), a few would look significant by chance alone. The Benjamini–Hochberg (BH) correction adjusts all 50 p-values together, so that among the results called significant at most 5% are expected to be false (Benjamini & Hochberg, 1995, p. 293). A result is significant when its adjusted p-value, p(BH), is below 0.05. BH relies on an assumption about how the tests are linked, and tests in the same corpus share children. So the stricter Benjamini–Yekutieli correction, which needs no such assumption (Benjamini & Yekutieli, 2001, p. 1165), was used as a check, and results that are significant with BH but not with it are marked as BH only.

Some checks, outside the BH correction, tested whether the main results hold: a mixed model instead of rmcorr, log age, the square root of the rates, Gleason's mother and father sessions and Garvey's partners tested separately, and the possessive with the possessive pronouns (Supplement B).

## 2.6 RQ2: replication in three pairs of corpora

The three pairs of section 2.2 were compared at their shared ages, with every RQ1 sample inside them (children per half-year band in Supplementary Table C1). A difference is always the second corpus minus the first.

Within each pair, the measure was put on a z scale (mean and standard deviation [SD] of all samples of both corpora), so that one margin fits every measure. One linear mixed model was fitted per pair and measure (30 models): measure ~ age + corpus + age:corpus + (1 + age | child). It fits one straight line for each corpus; the corpus term is the difference in level between the two lines, and the age:corpus term the difference in rate. If the two corpora differ in rate, the lines are not parallel and the gap between them is different at each age, so the level difference has to be read at one age, the midpoint of the shared ages. To do this, age was centred on the midpoint, so age 0 is the midpoint (28.5 months in pair A, 48.2 in pair B and 28.7 in pair C), and divided by its SD (all samples of both corpora). The midpoint depends only on the shared ages, so it is the same age for all ten measures of a pair, and it lies in the middle of the ages where both corpora have children, not at an edge where the data are thin. In pair B, where each child was recorded at about one age, the children's own rates cannot be estimated, so each child has only its own level, (1 | child). For pairs A and C, a rule set in advance would have switched to a simpler random-effect form if a model could not be fitted; none needed it. The models were fitted in R with lme4 (Bates et al., 2015) by restricted maximum likelihood (REML), with Satterthwaite degrees of freedom from lmerTest (Kuznetsova et al., 2017), because large-sample tests call differences significant too often in small samples (Luke, 2017, p. 1494).

Each level and rate difference got two tests (Lakens, 2017). The first, a two-sided test, asks whether the two corpora differ (95% CI). The second, an equivalence test made of two one-sided tests (TOST), asks whether the difference lies inside the margin. Without a correction, a difference is equivalent when its 90% CI lies inside the margin. BH was applied separately to the 60 difference tests and, for each margin, to the 60 equivalence tests. A difference is clearly different when its p(BH) is below 0.05, and equivalent when its TOST p(BH) is below 0.05. The planned margin was ±0.2 SD, Cohen's benchmark for a small effect (Lakens, 2017, p. 358). Each measure then got one verdict per pair and margin, by four rules applied in this order. It has **no age effect** when neither corpus clearly changes with age, that is, when the 95% CI of each corpus's own rate includes 0: then there is nothing to replicate. It is **not replicated** when one corpus clearly rises with age and the other clearly falls, or when its level or rate is clearly different. The difference test has no margin: a difference that exists means the corpora do not behave the same. It **replicates** when its level and its rate are both equivalent, that is, within the margin. Anything else is **inconclusive**.

Wider SD margins of 0.5 and 0.7 are also reported, as checks. On the z scale an SD margin is the same for every measure, but the measures grow at different speeds, so the same margin allows a different number of months of growth for each. At 0.7 SD, the margin was 6 to 11 months of growth for six of the nine measures that replicated (Supplement C). Two corpora that may differ by that many months of growth should not be used together to train RQ3's norm. So, after the first results, two band tests were added, with the margin in months of the pair's own growth (the mean of the two corpora's rates per month). The margins come from KIDEVAL, which compares a child with the children of the same 6-month age band (section 1.1): ±3 months is half a band and ±6 months one band. In a band test, the gap between the two corpus lines (Figure 5) must lie inside the margin both at the start and at the end of the shared ages, and so, because the lines are straight, at every shared age.

Six further checks test whether the verdicts depend on choices made in the main test: a per-child comparison instead of the mixed model (Welch's test; in pair B, a regression with HC3 standard errors; Long & Ervin, 2000), the level compared at two other ages, pair B with one child left out at a time, a simulation of the mixed model's error rates, Kenward–Roger instead of Satterthwaite, and two sensitivity runs, one with the short Wells samples used again and one without the thinnest age bands and the RQ1 outliers (Supplement C).

## 2.7 RQ3: development of the norm models

**Outcome and predictor.** The outcome is MLU in morphemes. The only predictor is age in months, since a norm gives the expected MLU at each age. This study's program counted MLU for the training samples of pair C and for all test samples. Each test sample therefore has one MLU value, and all three norms (mlu-replicate-ai, kideval-engu-toyplay-ai and kideval-table, described below) score that same value. When two norms give a sample different scores, the difference comes from the norms, not from the counting. For the database files, which hold KIDEVAL's counts but no transcripts, MLU was worked out from those counts (Supplement D); the two ways of counting give almost the same MLU (section 2.4).

**Scores and levels.** For a given age, each norm gives two numbers: the mean MLU expected at that age and the SD at that age. A sample's score is (child's actual MLU − expected mean MLU at the same age) ÷ SD at its age. The score places the sample in one of five levels: very low (below −2), low (−2 to −1), typical (−1 to +1), high (+1 to +2) and very high (above +2). The lines at 1 and 2 SD are the ones CLAN's EVAL uses to mark a difference (MacWhinney, 2026, section 8.4.3). Any such cut-off is a choice: the line between normal and impaired is "entirely arbitrary" (Paul & Norbury, 2012, p. 8; see also Bishop et al., 2016, p. 11). In research, an MLU 1 SD or more below age expectations has been one criterion for language impairment (Rice et al., 2006, p. 798).

**Three norms.** *mlu-replicate-ai* is trained on pair C of RQ2, the only pair whose MLU replicated by the ±6-month band test (and at 0.7 SD), so its two corpora differ by less than one KIDEVAL band at every shared age (section 2.6). Wells was not used, because its MLU was confirmed as the same as Manchester's only at 0.7 SD, not by the band test. *kideval-engu-toyplay-ai* is the same model trained, with the same training procedure, on KIDEVAL's database. *kideval-table* is KIDEVAL's own norm: the mean and SD of MLU of the database files in the child's 6-month band (four bands from 1;6–1;11 to 3;0–3;5). The bands are fixed: a child at the start of a band and a child at its end are compared with the same mean and SD. The two AI norms have no bands; their mean and SD change smoothly with age, month by month. In both training sets each sample counts once, as each file does in KIDEVAL's database; no file was removed or re-weighted, because that would remove part of what pooling does.

**The model.** A neural network was used because RQ3 asks how an AI model follows its training data, and a network can follow changes in the data from month to month, which a straight line cannot. The replicated training set has only 56 children, so the network is small: age is the only input, one or two hidden layers of tanh neurons follow, and the mean and the logarithm of the SD are the outputs. It is trained with the Gaussian negative log-likelihood (NLL), which judges the mean and the SD together (Nix & Weigend, 1994, as cited in Lakshminarayanan et al., 2017), using Adam optimisation (Kingma & Ba, 2014, as cited in Loshchilov & Hutter, 2019, p. 1) in PyTorch (Paszke et al., 2019). Eighteen versions were compared: every combination of 1 or 2 hidden layers, 2, 4 or 8 neurons per layer, and 250, 500 or 1,000 epochs (Supplementary Table D2).

**Internal validation, choice and recalibration.** Each version was checked by leave-one-child-out cross-validation: each child was left out in turn, with all its samples, and judged by a network trained on the other children. Each version was trained from 10 random starts, and the 10 networks were averaged (Lakshminarayanan et al., 2017). The check was judged by the NLL per left-out sample (the main number), the mean absolute error (MAE), and the share of left-out samples within 1 SD of the mean (about 0.68 if the SD is right). The version with the lowest NLL was chosen; a straight regression line of MLU on age, with one SD, was the baseline. The chosen version's SD was then recalibrated with one factor, the value that minimises the NLL of the left-out samples. The final model is the average of 10 networks of the chosen version trained on all training samples, with the recalibrated SD (Supplement D). Both final models are saved with the code, and Supplementary Table D4 gives the norms month by month.

**Same-network check.** The two training sets can choose different versions of the network. To see whether the version, and not the training data, explains a difference between the models, each model was also trained with the version the other model chose, by the same procedure, and the evaluations of section 2.8 were repeated for the two pairs of models that share a version (Supplementary Table D5).

## 2.8 RQ3: evaluation

**Synthetic children with a known level.** With real children nobody knows the right level, so the first test uses synthetic children: every whole month from 21 to 36 months combined with every MLU from 1.0 to 5.0 in steps of 0.1 (656 synthetic children; no transcript is used). Two rules based on Miller and Chapman (1981), the standard reference for MLU by age, set the known level: *brown-stages*, which compares the Brown stage of the MLU with the stage expected at that age, and *miller-chapman-1981*, which uses their expected mean and SD at each age with the five levels of the norms (Supplement D). Agreement with the rules, the first RQ3 result, was counted in two ways: the share of the 656 synthetic children that a norm puts in the same level (of five) as the rule, and a balanced share, the mean agreement within each of the rule's five levels, so that each level counts the same (Brodersen et al., 2010, p. 3122). The balanced share is needed because the grid holds many very high synthetic children, who would otherwise dominate the first share.

**Real test children.** Each test sample got a score and a group (one of the five levels) from each norm. The second RQ3 result is the number of samples in a different group with mlu-replicate-ai than with kideval-engu-toyplay-ai, the same model with other training data. Comparing kideval-engu-toyplay-ai with kideval-table shows the effect of KIDEVAL's band design on the same data. A change is yes+ when the first norm gives a higher group, and yes− when lower. For each norm, samples are also counted in each of the five groups.

**Training and test data differ** in ways that matter. The test corpora are all from the UK; mlu-replicate-ai includes a UK corpus, and KIDEVAL's database only 29 British files of 1,258. MPI-EVA-Manchester comes from the same research group as Manchester. And 55 test samples are a little older than the oldest training sample of mlu-replicate-ai (36.33 months), but inside the month 3;00.

### 2.9 Software and equipment

The analysis is one program written in Python for this study. Only the mixed models are fitted in R (R Core Team, 2026), called from the Python program, because the standard Python package (statsmodels) has no small-sample degrees of freedom for mixed models (section 2.6). Random seeds are fixed, so a run can be repeated. The versions, the hardware and the checks of the code are given in Supplement A.

## 3. Results

### 3.1 Data

Figure 1 shows the flow of files and samples, and Table 1 the numbers per corpus. Of the 1,099 samples, 66 had fewer than 50 usable utterances and were left out (Wells 53, Champaign 6, Garvey 6, Gleason 1). One Wells child lost all nine samples. Of the 1,033 samples used, 35 had fewer than 100 words (Champaign 13, Wells 22) and count for MLU only. Manchester has about 34 sessions per child, Champaign 3 to 6 and Wells up to 10. After 3;08, Wells has only 17 samples, 16 of them one each from 16 children at 4;07 to 5;00. By their ages, they fit an extra recording that was made in the month before school, in a different way from the others (Wells & French, 1980, p. 6).

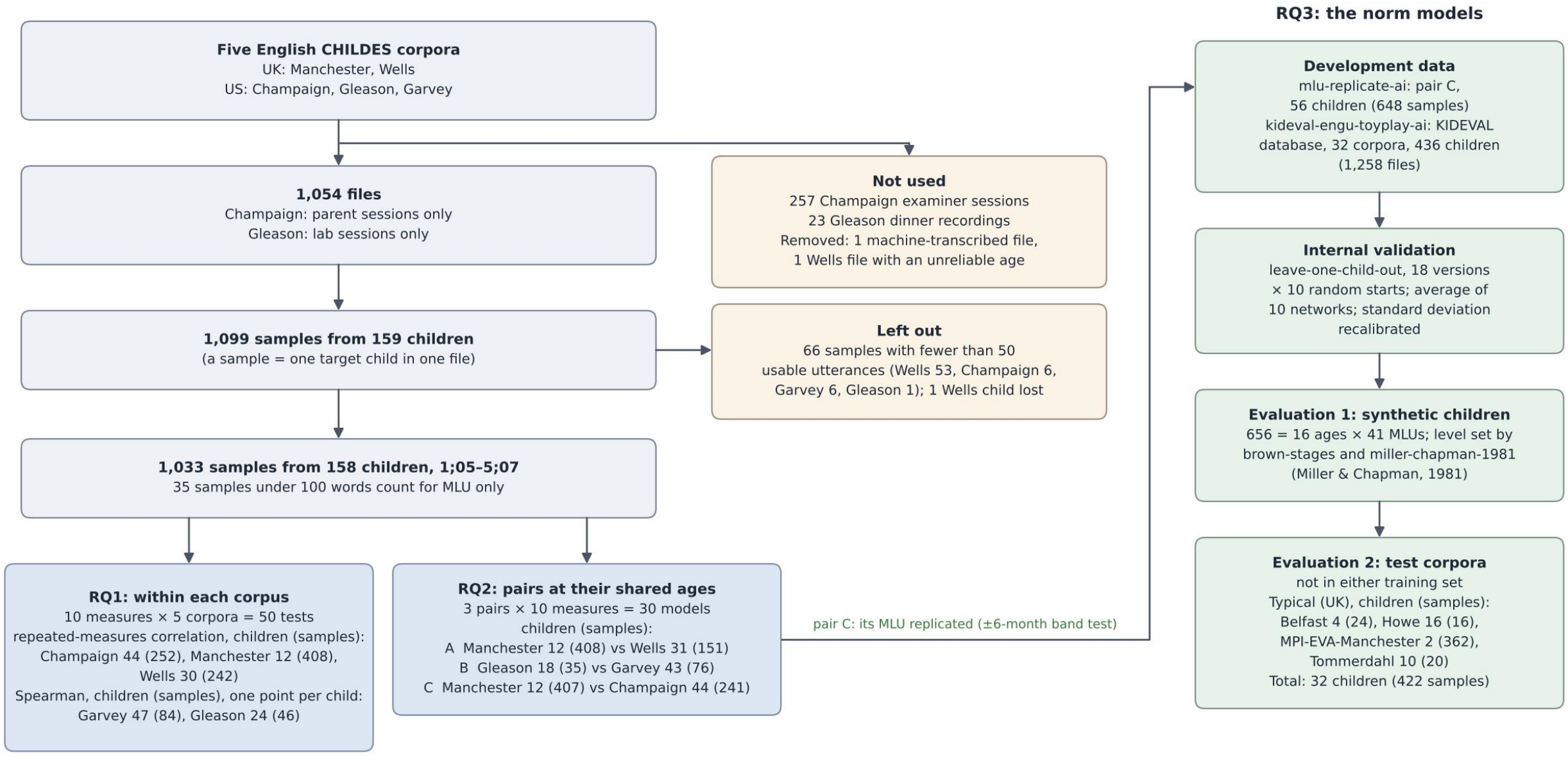

**Figure 1.** Flow of corpora, files, samples and children through the study. The five corpora of RQ1 and RQ2 on the left; the data of RQ3 on the right. Numbers of samples are given as children (samples) where both matter. In the RQ1 and RQ2 boxes, the samples are those for MLU. NDW and the grammatical forms need at least 100 words, so Wells and Champaign have fewer samples for them. Wells has one child more in RQ2 than in RQ1: that child has only one sample, which rmcorr cannot use (section 2.5) but the mixed model can.

## 3.2 RQ1: age effects within each corpus

All 50 tests could be run, and 29 were significant after the BH correction: 26 also with Benjamini–Yekutieli and 3 with BH only (Garvey plural, Garvey copula, Wells NDW). Figure 2 shows every test; Supplementary Table B1 gives every number.

Within children, in the three longitudinal corpora, 8 of the 10 measures rose with age in every corpus: MLU, NDW, progressive, past tense, 3rd person -s, articles, copula and auxiliary. MLU had the largest r in each (+0.89 in Champaign and Manchester, +0.83 in Wells), a rise of 0.134, 0.140 and 0.076 morphemes per month (95% CIs 0.120 to 0.147, 0.125 to 0.157 and 0.069 to 0.084). The plural and the possessive did not change significantly in any of them; the fall of the possessive in Manchester (r −0.28, p(BH) 0.0505) is borderline. The possessive was rare: 37% to 51% of the samples in four corpora had none.

Between children, fewer measures went with age. In Garvey (47 children, 2;10 to 5;07), older children had a higher MLU (rho +0.58, 95% CI +0.33 to +0.75), NDW (+0.46) and past tense rate (+0.44); the plural rose and the copula fell, both with BH only. In Gleason (24 children, 2;01 to 5;02) no test was significant; with 24 children, rho must be about 0.40 to reach $p < 0.05$ even before the correction, and the largest was the auxiliary (+0.42, p(BH) 0.064).

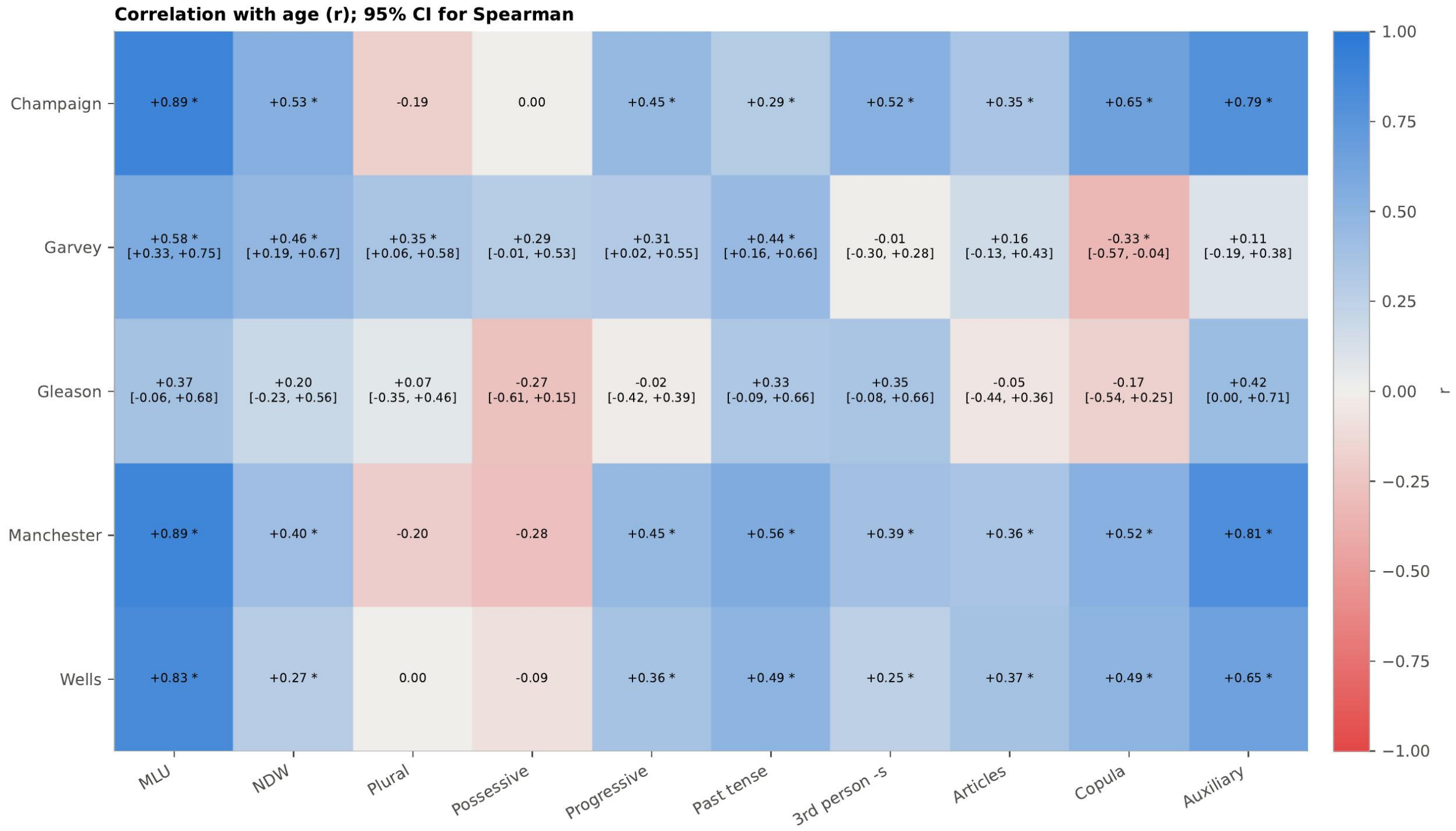

**Figure 2.** RQ1: how strongly each measure goes with age in each corpus. Colour and number = r: Spearman rho for Gleason and Garvey (one point per child, with its 95% CI in brackets), rmcorr r for Champaign, Manchester and Wells (within children). Blue = rises with age, red = falls. * = significant after Benjamini–Hochberg over the 50 tests. The two tests answer different questions, so the rows should not be ranked against each other.

Figure 3 shows MLU against age. In Wells the straight line runs above the data at the oldest ages: in the 16 children with a late recording, MLU was 3.61 at about 3;06 and 3.81 at 4;07 to 5;00, and 7 of them were lower at 5;00. Log age therefore fitted Wells better (r +0.87 against +0.83), but without the 16 late samples the two fitted equally well, as in Champaign and Manchester.

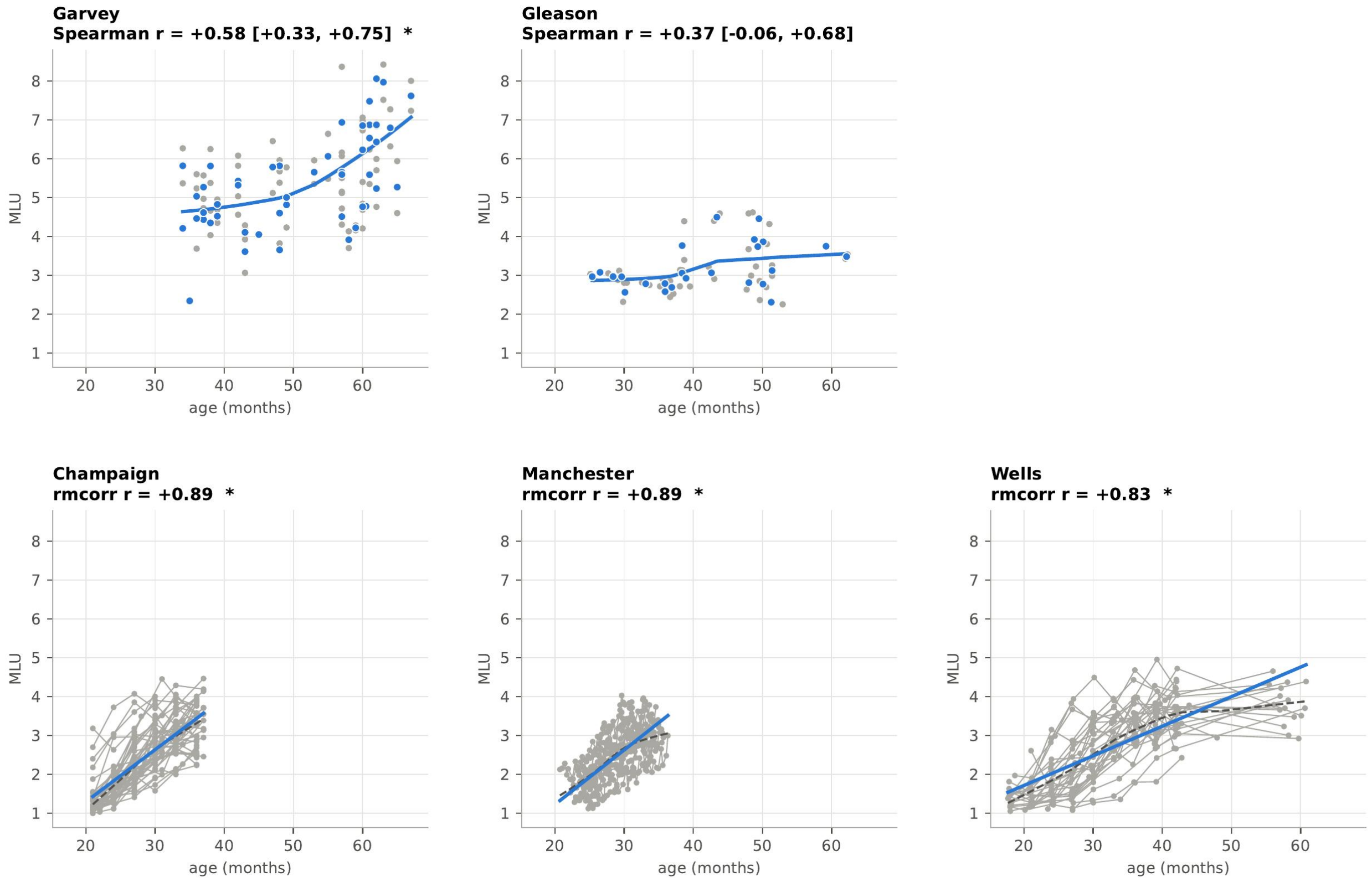

**Figure 3.** RQ1: MLU in morphemes against age in months. Top row, Spearman corpora: grey dots are samples, blue dots child means (what the test uses), the blue curve a LOWESS trend (locally weighted smoothing). Bottom row, rmcorr corpora: one grey line per child, the blue straight line with the rmcorr slope, and a dashed LOWESS curve through all samples. Same scales in every panel. * = significant after Benjamini–Hochberg.

The checks support the main results (Supplement B). The mixed model gave the same conclusion in 29 of the 30 rmcorr tests. The bootstrap p-value was larger than rmcorr's own in 28 of 30 tests; with rmcorr's own p-value, three more falls would have been significant (the plural in Champaign and Manchester, the possessive in Manchester).

## 3.3 RQ2: replication between pairs of corpora

Supplementary Table C2 gives, for every pair and measure, the gap between the two corpora at the start, the midpoint and the end of the shared ages and each corpus's own rate. Supplementary Figures C1 and C2 show the level and rate differences with their CIs, and Figure C3 shows the band test.

**The planned test (±0.2 SD).** No measure replicated in any pair (Table 3, Figure 4). Six pairs and measures were not replicated (clearly different part in brackets): A NDW (rate), B MLU (level), and C possessive (level and rate), progressive (level), past tense (rate) and auxiliary (rate). Fifteen were inconclusive, because the CIs were wider than the margin: showing equivalence at this margin with 80% power needs about 429 children per group, for two independent groups with one score per child and no true difference (Lakens, 2017, p. 358, Table 1), and these corpora have 12 to 44 children each at the shared ages. Nine had no age effect to replicate, among them six of the ten measures in pair B.

**The other margins.** The 0.5 SD margin and the ±3-month band test gave the same verdicts as the planned margin. At 0.7 SD, nine measures replicated: MLU, the possessive, the progressive, the past tense and the copula in pair A, and MLU, NDW, the articles and the copula in pair C. By the ±6-month band test, only MLU in pair C replicated. In pair B, no measure replicated at any margin. The six pairs and measures that were not replicated at the planned margin stayed not replicated at every margin (Table 3, Figure 4).

**Table 3.** RQ2 verdicts over the 30 pairs and measures (3 pairs × 10 measures), at the planned margin and at the checks. Figure 4 gives the verdict of each measure. The SD margins are on the z scale of each pair; the band tests give the margin in months of the pair's own growth.

| Test or margin | Result | Details |
| --- | --- | --- |
| 0.2 SD (planned) | 0 of 30 replicated | 6 not replicated, 15 inconclusive, 9 no age effect |
| 0.5 SD | 0 of 30 replicated | Same verdicts as the planned margin |
| 0.7 SD | 9 of 30 replicated | 5 in pair A, 4 in pair C |
| ±3-month band test | 0 of 30 replicated | Same verdicts as the planned margin |
| ±6-month band test | 1 of 30 replicated | MLU in pair C |

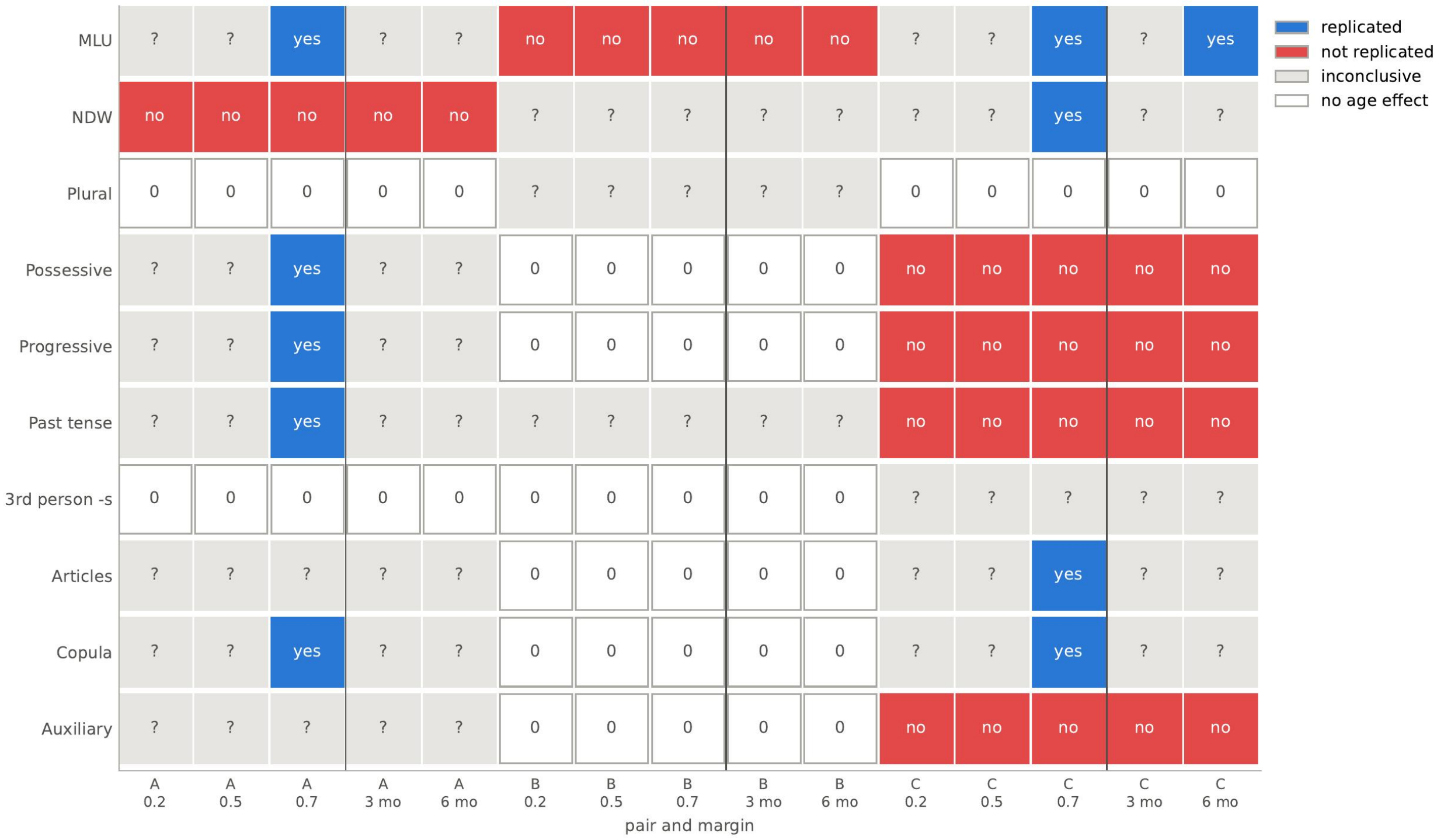

**Figure 4.** RQ2: which measures replicate in which pair, at which margin. yes = replicated (blue), no = not replicated (red), ? = inconclusive, 0 = no age effect to replicate. 0.2 SD is the planned margin; 0.5 and 0.7 SD and the band tests (±3 and ±6 months of the pair's growth) are checks.

**MLU.** MLU came closest to replication. In pair C the two lines lay within about half a month of growth of each other at every shared age (gap +0.06 morphemes at the start, +0.01 at the end; rates 0.140 and 0.137 morphemes per month). It replicated by the ±6-month band test and at 0.7 SD, but not by the ±3-month test: the 90% CIs of both gaps lay inside ±3 months, but after the correction over the 48 three-month tests the TOST p(BH) was 0.585. In pair A the lines stayed within about 2 months of growth, but only the 0.7 SD margin confirmed it: in the ±6-month band test the gap at the end of the shared ages could not be shown to lie within the band after the correction (TOST p(BH) 0.080). In pair B, MLU clearly differed: Garvey was higher at every shared age, by 1.33 to 2.34 morphemes, and by 1.33 SD at the midpoint (p(BH) $< 0.001$; Figure 5). With any one child left out, the difference stayed between 1.27 and 1.38 SD and stayed clear in all 61 runs.

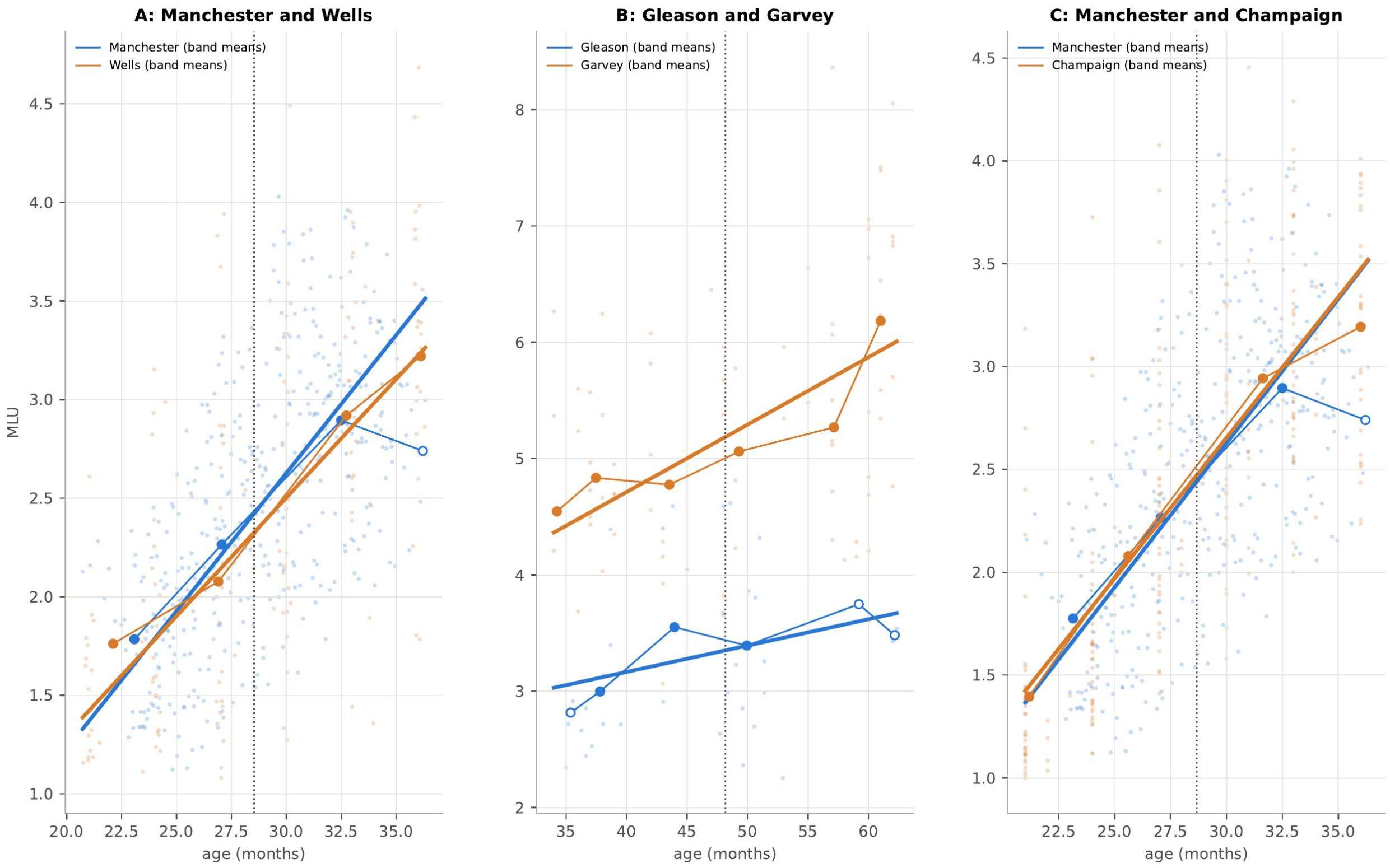

**Figure 5.** RQ2: MLU in the two corpora of each pair at their shared ages. Small dots: samples. Large dots joined by lines: the corpus mean per half-year age band (open circle: fewer than 3 children in that band). Straight lines: each corpus's line from the mixed model, on the measure's own scale. Dotted line: the midpoint of the shared ages, where the level is compared. Blue: the first corpus of the pair; orange: the second.

**Other measures.** Where two corpora clearly differed, it was mostly a grammatical form in pair C: the possessive (level and rate), the progressive (level), the past tense and the auxiliary (rate); in pair A only the rate of NDW clearly differed. Manchester's lines looked different from both of its partners in the same way: its possessive started high and fell while Wells and Champaign stayed low and flat, its auxiliary started lower and grew faster, and its past tense grew faster. These differences were clear in pair C but not in pair A, where the possessive and the past tense even replicated at 0.7 SD. Wells and Champaign differ from each other in setting and country, so such differences may lie in Manchester rather than in the factor each pair was chosen for. Supplement C also reports the gaps and rates inspected manually, without a margin or verdict rule.

**Checks.** The checks did not change the main results (Supplement C). The per-child comparison gave the same outcome as the mixed model for 55 of the 60 differences, all 96 simulation checks passed, and with Kenward–Roger 29 of the 30 verdicts were the same. In the sensitivity runs, no verdict moved between replicated and not replicated.

### 3.4 RQ3: the two norm models

All 18 versions fitted unseen children almost equally well, and both chosen networks were only a little better than a straight line (Supplementary Tables D1 and D2). The two training sets chose different versions: 1 hidden layer × 2 neurons (1×2) for mlu-replicate-ai and 2 hidden layers × 8 neurons (2×8) for kideval-engu-toyplay-ai, both with 250 epochs. By the NLL on unseen children, mlu-replicate-ai scored 0.815 against 0.834 for a straight line, and kideval-engu-toyplay-ai 1.529 against 1.544. After recalibration, 68.4% and 75.1% of left-out samples lay within 1 SD. The second share is above the 68% of a normal spread: the pooled database has many files close to the mean and a few very far from it.

The two models learned different norms (Table 4, Figure 6). kideval-engu-toyplay-ai expected a higher MLU at every month, by 0.15 (2;06) to 0.79 (1;10) morphemes, and its SD was about twice as wide (0.91 to 1.37 against 0.49 to 0.56). Its curve rose slowly from 2.27 at 1;09 to 2.90 at 2;06, jumped by 0.79 morphemes in three months to 3.69 at 2;09, and was then flat. For comparison, Miller and Chapman's line grows by 0.31 morphemes in three months (1981, p. 156), and mlu-replicate-ai by 0.24 between 2;06 and 2;09. The size of the jump depends partly on the version of the network: with mlu-replicate-ai's version (1×2), kideval-engu-toyplay-ai rose more smoothly, but still by 0.46 morphemes from 2;06 to 2;09 (same-network check, section 2.7).

**Table 4.** The three norms at six ages: expected MLU in morphemes (SD). Supplementary Table D4 gives every month.

| Age | mlu-replicate-ai | kideval-engu-toyplay-ai | kideval-table | Straight line of pair C |
| --- | --- | --- | --- | --- |
| 1;09 | 1.49 (0.49) | 2.27 (1.37) | 2.06 (1.16) | 1.51 (0.53) |
| 2;00 | 1.78 (0.50) | 2.52 (1.22) | 2.81 (1.02) | 1.88 (0.53) |
| 2;03 | 2.28 (0.53) | 2.71 (1.07) | 2.81 (1.02) | 2.24 (0.53) |
| 2;06 | 2.75 (0.56) | 2.90 (0.91) | 3.26 (1.09) | 2.61 (0.53) |
| 2;09 | 2.98 (0.56) | 3.69 (1.35) | 3.26 (1.09) | 2.98 (0.53) |
| 3;00 | 3.08 (0.56) | 3.68 (1.22) | 3.85 (1.33) | 3.35 (0.53) |

The jump follows the mix of corpora in the database (Supplementary Table D3). At 30 months the database holds 275 files, with a mean MLU of 2.81, about the same as pair C's (2.80); 198 of them come from two studies that recorded many children at that age. At 31 to 34 months each month has only 49 to 69 files, many from a few children recorded many times with high MLUs, and the mean MLU of the files jumps to 3.47 to 4.00, while in pair C it rises evenly.

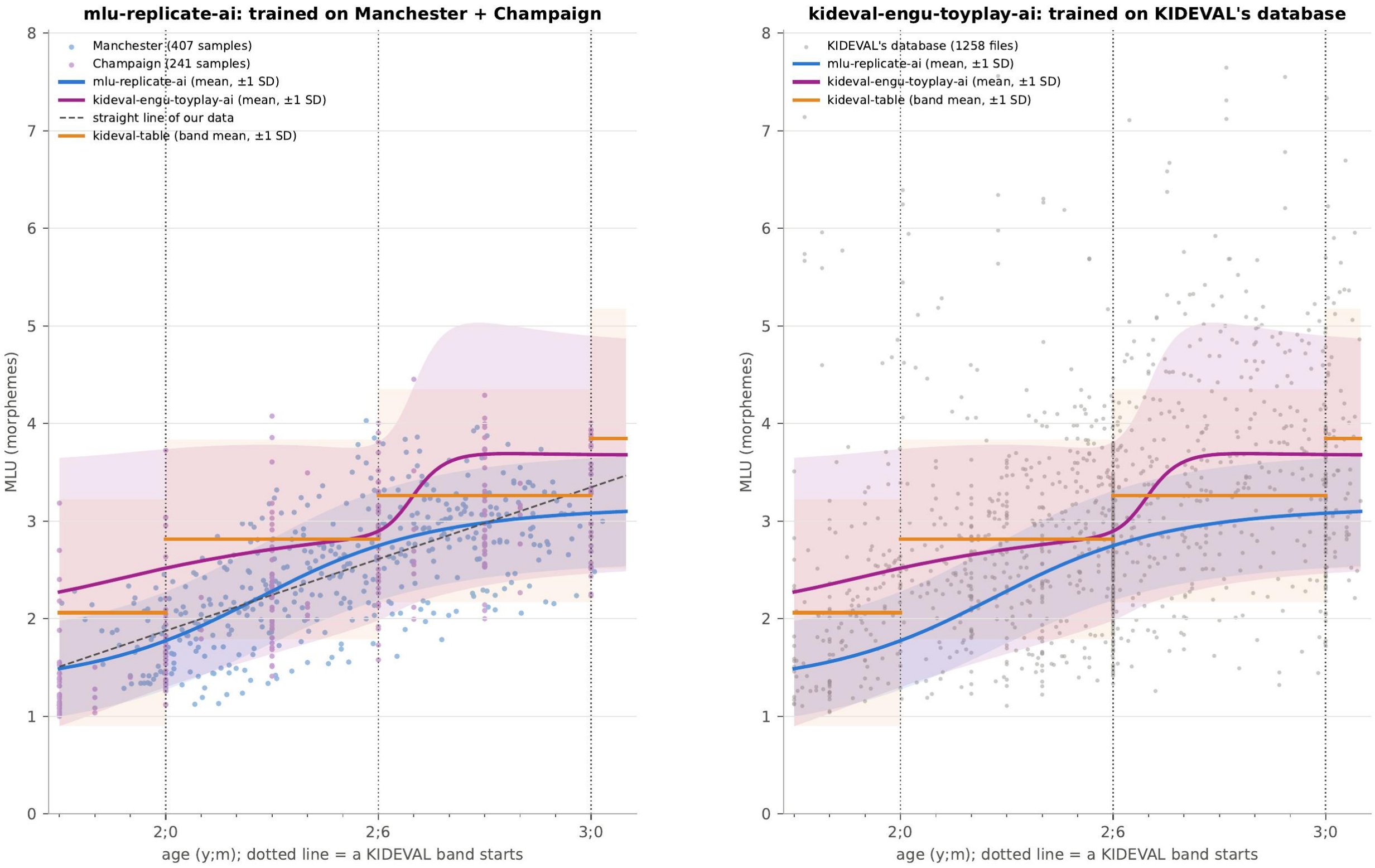

**Figure 6.** RQ3: the two AI norms and KIDEVAL's table (line: the mean MLU; shaded band: ±1 SD). Left: the training samples of mlu-replicate-ai (pair C), with the straight line of these samples (dashed). Right: the training samples of kideval-engu-toyplay-ai (KIDEVAL's database). Dotted lines mark where a KIDEVAL age band starts.

## 3.5 RQ3: synthetic children with a known level

**The first RQ3 result.** mlu-replicate-ai agreed most with both rules, brown-stages and miller-chapman-1981, on every count (Table 5, Figure 7). It gave the rule's level to 452 of the 656 synthetic children (69%) by brown-stages and to 571 (87%) by miller-chapman-1981; kideval-engu-toyplay-ai did so for 163 (25%) and 265 (40%), kideval-table for 166 (25%) and 272 (41%), and the two rules agreed with each other for 422 (64%), because brown-stages has fixed stages, while miller-chapman-1981 uses the mean and SD at each age. The difference between the two AI norms did not depend on the version of the network: with the other model's version (2 hidden layers × 8 neurons for mlu-replicate-ai, 1 hidden layer × 2 neurons for kideval-engu-toyplay-ai), mlu-replicate-ai agreed with the rules for 70% and 85% of the synthetic children, and kideval-engu-toyplay-ai for 26% and 42% (Supplementary Table D5).

**Table 5.** First RQ3 result: agreement of each norm with each rule, over the 656 synthetic children. Each cell: brown-stages / miller-chapman-1981. Same level = of five levels; balanced share = the mean agreement within each level of the rule.

| Norm | Same level | Balanced share |
| --- | --- | --- |
| mlu-replicate-ai | 69% / 87% | 63% / 84% |
| kideval-engu-toyplay-ai | 25% / 40% | 33% / 40% |
| kideval-table | 25% / 41% | 31% / 40% |
| The other rule | 64% | 55% / 54% |

The KIDEVAL norms almost never called a synthetic child high. Of the 86 synthetic children that miller-chapman-1981 calls high, kideval-engu-toyplay-ai called none high and kideval-table one; of the 80 that brown-stages calls high, neither called any. Of the very high ones they called 5% to 13% very high, against 77% to 96% for mlu-replicate-ai. Their range of typical MLUs is very wide: at 1;09, an MLU from 0.90 to 3.65 is typical for kideval-engu-toyplay-ai and from 0.90 to 3.22 for kideval-table, against 1.23 to 2.00 for miller-chapman-1981, 1.00 to 1.99 for brown-stages and 1.00 to 1.98 for mlu-replicate-ai. mlu-replicate-ai agreed least with brown-stages where that rule says high (26%) or low (51%); brown-stages has sharp steps at the stage limits, where a norm with an SD still says typical. Figure 8 shows the level of every synthetic child by each rule and norm.

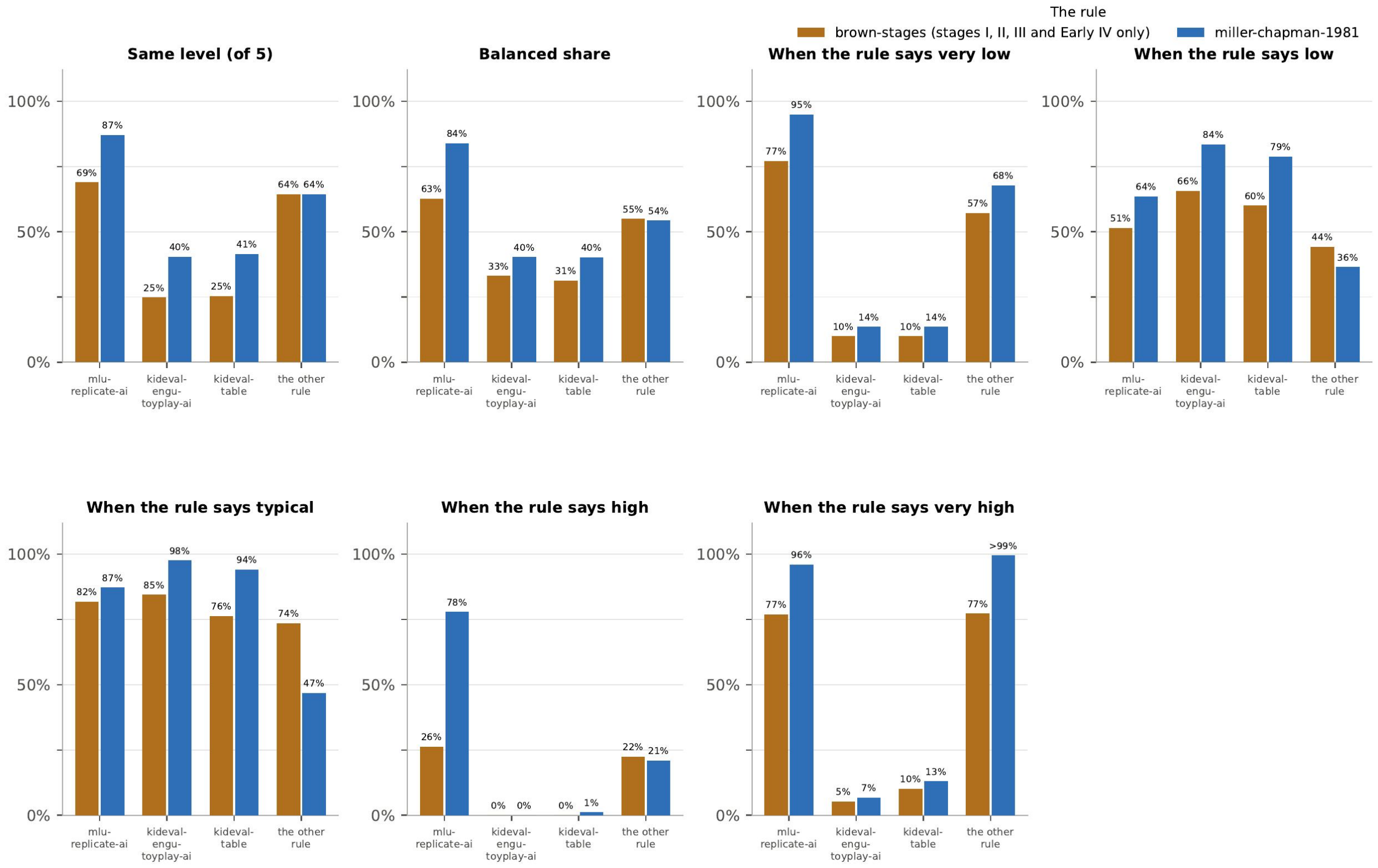

**Figure 7.** RQ3, synthetic children: how often each norm gives a synthetic child the same level as each rule, brown-stages or miller-chapman-1981 (bar colour = the rule). Top row: the same level (of five), the balanced share, and the same level when the rule says very low or low. Bottom row: when the rule says typical, high or very high. 'The other rule' compares brown-stages with miller-chapman-1981 and the other way round: the brown bar is how often miller-chapman-1981 gives a synthetic child the same level as brown-stages, and the blue bar how often brown-stages gives the same level as miller-chapman-1981.

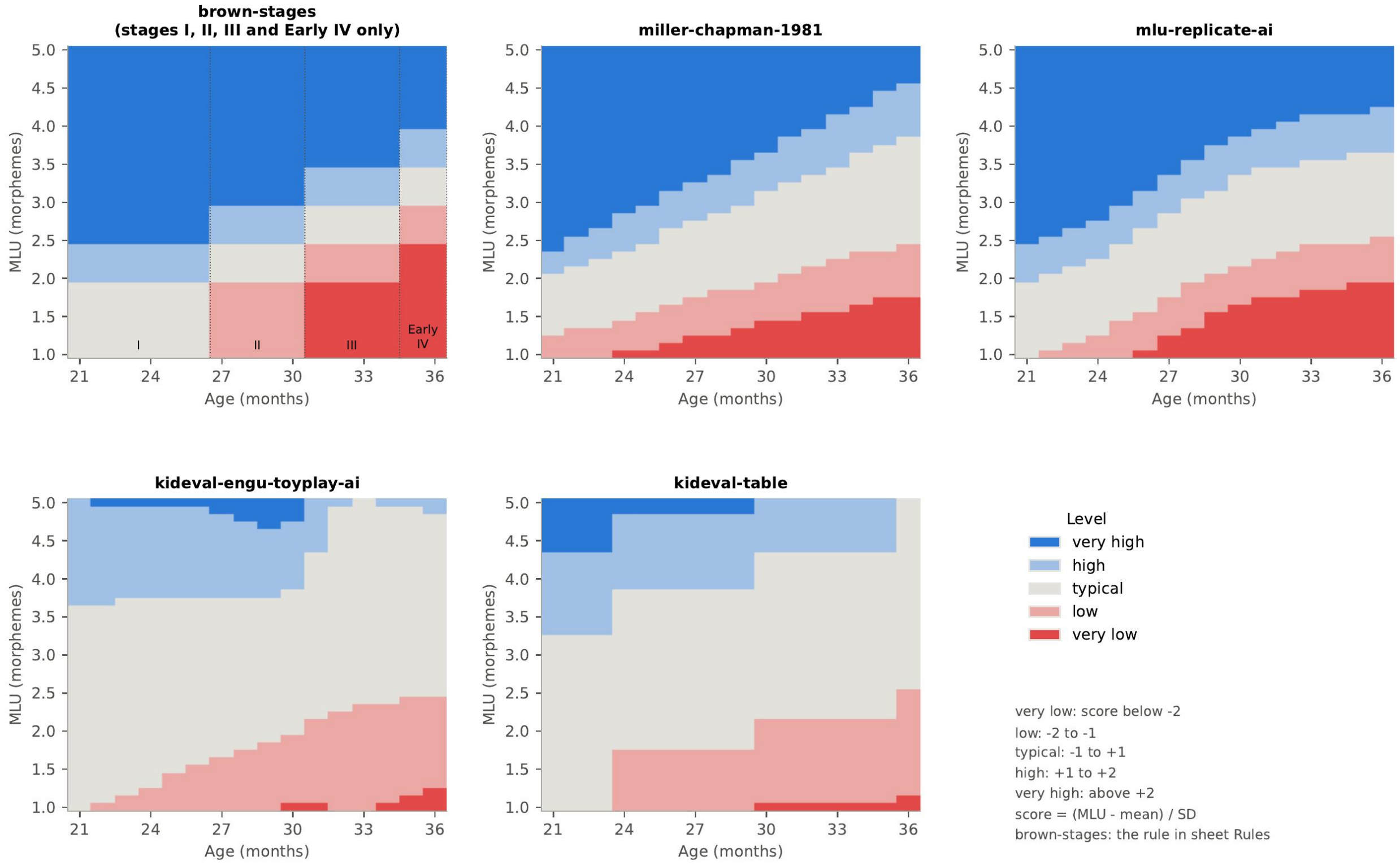

**Figure 8.** RQ3: the level of every synthetic child by each rule and each norm. Red: very low; pink: low; grey: typical; light blue: high; dark blue: very high. A norm that agrees with a rule has the same colours in the same places. brown-stages tests only the stages expected at 1;09–3;00 (I, II, III and Early IV).

## 3.6 RQ3: real test children

**The second RQ3 result.** With the same model and training procedure, 67 of the 422 test samples (15.9%) ended up in a different group with mlu-replicate-ai than with kideval-engu-toyplay-ai, a difference that comes from the training data alone (Table 6, Figure 9; Supplementary Figure D1). The changes had a direction: mlu-replicate-ai mostly put samples in a higher group (yes+ 57, yes− 10), and its average score was higher in every test corpus. When both models used the same version of the network, the training data moved 70 samples (16.6%), with either version: both 1×2 or both 2×8 (Supplementary Table D5).

**Table 6.** Second RQ3 result: test samples in a different group with mlu-replicate-ai than with kideval-engu-toyplay-ai. yes+ = a higher group with mlu-replicate-ai; yes− = a lower one. Last column: the average score with each norm.

| Test corpus | Samples | Different group | yes+ | yes− | Average score, mlu-replicate-ai / kideval-engu-toyplay-ai |
| --- | --- | --- | --- | --- | --- |
| Belfast | 24 | 10 (41.7%) | 10 | 0 | +0.83 / −0.08 |
| Howe | 16 | 3 (18.8%) | 3 | 0 | +0.09 / −0.57 |
| MPI-EVA-Manchester | 362 | 42 (11.6%) | 32 | 10 | −0.09 / −0.52 |
| Tommerdahl | 20 | 12 (60.0%) | 12 | 0 | +1.49 / +0.38 |
| All | 422 | 67 (15.9%) | 57 | 10 | +0.05 / −0.45 |

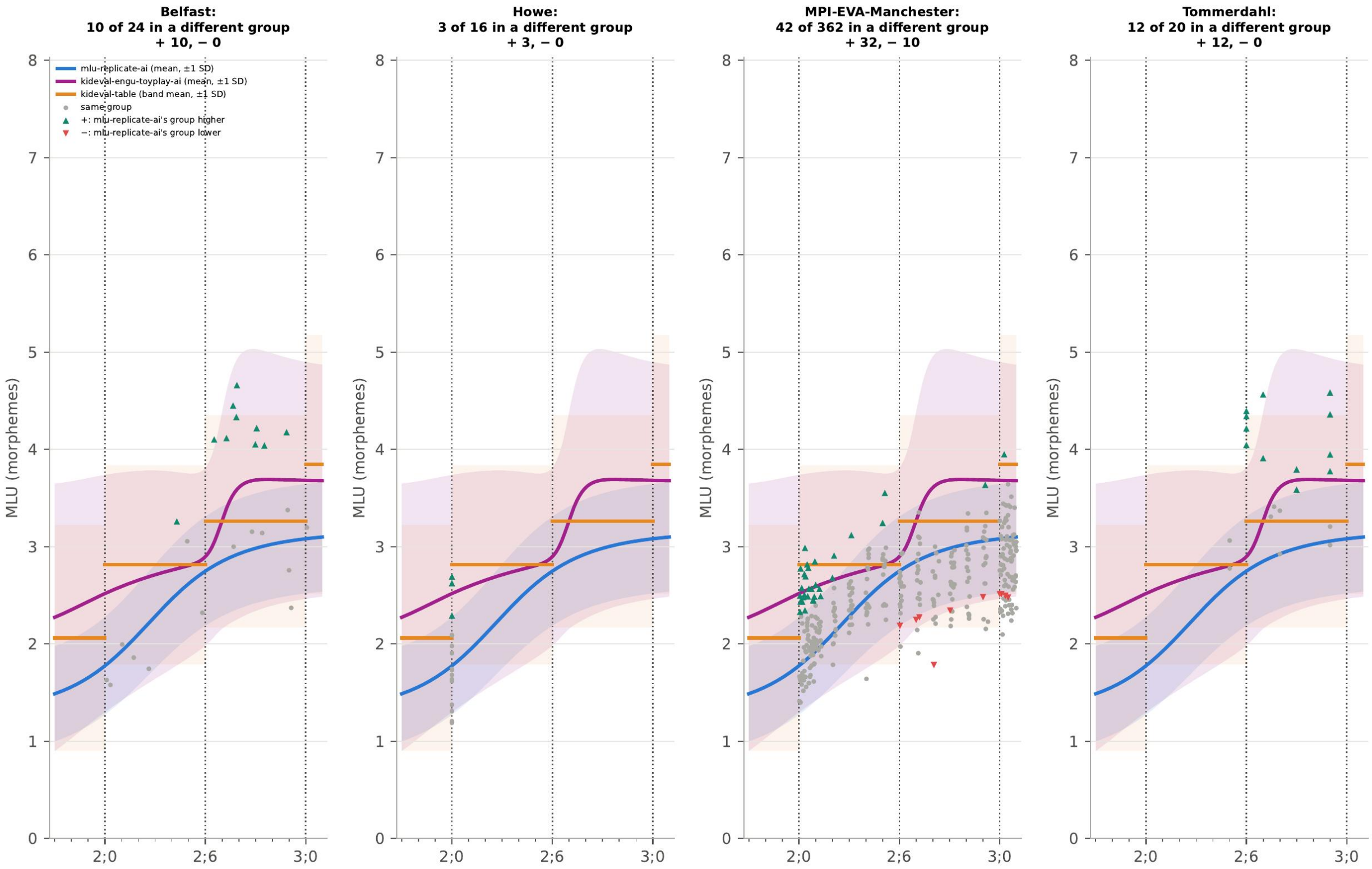

**Figure 9.** RQ3: every test sample at its age and MLU, with the three norms (line = mean, band = ±1 SD; blue: mlu-replicate-ai, purple: kideval-engu-toyplay-ai, orange: kideval-table). Grey dot: the same group with both AIs; green triangle up (+): a higher group with mlu-replicate-ai (yes+ in Table 6); red triangle down (−): a lower group (yes−). One panel per test corpus.

**Levels of the test samples.** All test children are typically developing. mlu-replicate-ai called 11% of the samples low and 14% high or very high, close to the 16% and 16% of a normal spread, while the KIDEVAL norms called 9% and 14% low, only 1% high and none very high (Table 7; per corpus in Supplementary Table D8). Only mlu-replicate-ai called a sample very low (one, in MPI-EVA-Manchester). The high and very high calls of mlu-replicate-ai were most frequent in Tommerdahl (12 of 20 samples, 7 of them very high) and Belfast (10 of 24, 6 very high); MPI-EVA-Manchester had 32 of its 362 (1 very high). These children may simply be ahead: by miller-chapman-1981, 16 of the 20 Tommerdahl and 11 of the 24 Belfast samples are high or very high. With 10 and 4 children, this cannot be told for sure.

**Table 7.** RQ3: the levels of the test samples with each norm. Very low = below −2; low = −2 to −1; typical = −1 to +1; high = +1 to +2; very high = above +2.

| Norm | Samples | Very low | Low | Typical | High | Very high |
| --- | --- | --- | --- | --- | --- | --- |
| mlu-replicate-ai | 422 | 1 (<1%) | 46 (11%) | 318 (75%) | 43 (10%) | 14 (3%) |
| kideval-engu-toyplay-ai | 422 | 0 | 38 (9%) | 378 (90%) | 6 (1%) | 0 |
| kideval-table | 422 | 0 | 61 (14%) | 355 (84%) | 6 (1%) | 0 |

**Design or data.** Changing the data with the same method (the two AIs) moved 67 samples (15.9%); changing the method with the same data (kideval-engu-toyplay-ai against kideval-table) moved 59 (14.0%); mlu-replicate-ai against kideval-table moved 110 (26.1%) (Supplementary Table D7). KIDEVAL's band design showed most in Howe, whose 16 children are all 2;00, the first month of the band 2;0–2;5: kideval-table gave them lower scores (average −0.97 against −0.57) and called 9 of them low, against 2. On the synthetic children the design hardly mattered: the two KIDEVAL norms agreed with the rules almost equally (Table 5). On both kinds of children, the choice of data mattered more than the method.

# 4. Discussion

## 4.1 Main findings

Inside the corpora, age effects were common: in all three longitudinal corpora, 8 of the 10 measures rose with age within the same children, MLU most clearly. Between corpora, at the ages they share, agreement could seldom be shown. MLU came closest: it replicated between Manchester and Champaign, but only with a wider margin than planned. Several measures clearly differed, mostly in the rate or level of a grammatical form between Manchester and Champaign, and MLU differed between Gleason and Garvey. For many others the data could not tell.

The norm learned by the same neural network depended on its training data. Trained on pooled data, it expected higher MLUs, allowed a wider spread, and rose in a jump that followed which corpora had files at which month. It agreed less with the two rules (brown-stages and miller-chapman-1981) on synthetic children, and on real children it moved 16% of the samples to another group. Trained on the pair that replicated, it agreed with brown-stages for 69% and with miller-chapman-1981 for 87% of the synthetic children.

## 4.2 Relation to earlier work

The strong within-child rise of MLU agrees with the close link of MLU and age in young children (Miller & Chapman, 1981, p. 154; Rondal et al., 1987, p. 437). Champaign's MLU means at 21, 24, 27 and 30 months (1.40, 1.78, 2.36, 2.81) are close to those reported for the same parent sessions (1.34, 1.86, 2.46, 2.93; Hadley et al., 2014, p. 893), although the two studies count MLU differently. The weak between-children results in Gleason fit the report that a single sample's MLU predicts age poorly at 24 to 48 months (Klee & Fitzgerald, 1985, p. 258). A flattening of MLU after about 36 months, as in Wells, was reported in children followed over time while a grammar score kept rising (Scarborough, 1990, as cited in Scarborough et al., 1991, p. 27); in Wells, however, the late recording was made in a different way (section 3.1), so this study cannot say when growth slowed or whether the method plays a part. The weak results for rare forms fit the finding that their rates vary widely between samples of the same child (Tommerdahl & Kilpatrick, 2013, p. 179).

In pair B, Garvey's children, who talked with another child, had an MLU about 1.3 SD higher at the midpoint of the shared ages than Gleason's children, who talked with a parent. Published work reports that MLU depends on the partner (Miller & Chapman, 1981, p. 158), and that a Garvey child's utterance length changed with the partner and the role played (Garvey, 1979). But the two corpora also differ in decade, lab and transcription, so the link to the partner is an assumption, not a proven cause (Gowenlock et al., 2026, p. 2). Likewise, this study does not know why Manchester's lines differ from both of its partners in the same way.

### 4.3 What this means for norms and for AI training data

KIDEVAL is careful about its pooled comparisons: in the version used here, its options dialog warns that "current comparisons are preliminary and should not be used for clinical diagnosis". The results here suggest one more step before pooling: check whether the corpora replicate, measure by measure, at the ages they share. Where they do not, pooled data can carry differences between sources into a norm. The pooled network learned such a pattern: its jump between 2;06 and 2;09 follows the files in its training data, not a change in how fast children grow. In the X-ray study, likewise, the more a hospital system predicted the outcome, the more the model exploited it (Zech et al., 2018, p. 11). By the definition of Bang et al. (2025, p. 24130), this is not model hallucination but a factuality error. The same child can also come out at different SD distances in different programs (Pezold et al., 2020, p. 109).

KIDEVAL's band design also matters: a child at the start of a 6-month band is compared with older children and gets a lower score (as in the Howe test corpus, section 3.6), which a smooth norm avoids. Most of the disagreement with the rules, however, came from the data the norm is built from, not from the version of the network (section 3.5). That it came from the pooling itself, and not from other ways the two training sets differ, is supported by what the pooled network learned, but not proven.

### 4.4 Fairness

A norm fits best the children it was built from. All test corpora were British; on them mlu-replicate-ai, which includes a British corpus, gave an average score near 0 (+0.05), and kideval-engu-toyplay-ai, built almost entirely from North American corpora, a lower one (−0.45). Country is thus mixed with training data in the real-children test, though not in the synthetic-children test, whose rules come from US children. CHILDES itself is not representative of all children: it over-represents wealthier countries, higher parental education, urban settings and smaller households (Scaff et al., 2025, p. 1). Dialect, social class and sex were not examined here, and a norm built from these corpora should not be used for children unlike them.

### 4.5 Limitations

The corpora have few children (Manchester 12, Gleason 24), so small differences could not be shown to be absent, and many verdicts are inconclusive. Each pair differs in more than its named factors, so a difference cannot be traced to one factor. Champaign, for example, was transcribed in SALT (Systematic Analysis of Language Transcripts) and converted to CHAT, the CHILDES transcription format. All measures rest on automatic %mor tags; the tagging code was reviewed and test files passed, but only five files were checked by hand. The grammatical forms are rates of use, not accuracy, and rare forms have many zeros. The models of RQ2 assume straight lines within the shared ages. Leaving out short samples removed some of the least talkative young Wells children.

For RQ3, the two training sets differ in more than pooling (country, size, activities, and the program that counted MLU), and one test corpus, MPI-EVA-Manchester, gives 362 of the 422 test samples, from two children (section 2.8). The synthetic children form a grid of ages and MLUs, not a sample of real children. The chosen version's check is slightly optimistic, because it was chosen and recalibrated on the same check. RQ3 covers only MLU and only ages 1;09 to 3;00.

### 4.6 Use of the model and next steps

mlu-replicate-ai is a research model, not a clinical tool. It should only score samples like its training data: MLU counted from %mor with the same rules and tagging, at least 50 usable utterances, and an age inside 1;09 to 3;00. Using it needs a CHAT transcript and the study's code, or the monthly table in Supplementary Table D4. The study's program is meant for researchers who want to explore replication in other English corpora that are transcribed and tagged in CHAT. Its RQ1 and RQ2 parts test other corpora for age effects and replication. Its RQ3 part trains the same neural network on two different training sets and shows how the choice of training data changes how children are judged. All this needs only small changes to the code, mainly the corpus names and the pairs. Next steps are to test replication in more corpora and measures, and to evaluate the norm on typical North American children outside KIDEVAL's database and on children with language difficulties. Leaving out thin age bands and outliers did not make the corpora comparable here; methods such as ComBat (Johnson et al., 2007) could be tried. Future work could also allow for curved growth and test replication with other methods, such as generalized additive models (GAM; Wood, 2017). With the wider 0.7 SD margin, NDW and several grammatical forms also replicated (section 3.3). NDW could get a norm in the same way as MLU, since KIDEVAL also gives a norm for it. For the grammatical forms, KIDEVAL counts Brown's morphemes but, in the version used here, gives no mean or SD for them, so a norm for the forms would need another reference standard to be compared with.

## 5. Conclusions

Corpora should be checked for replication before they are pooled into norms or into training data for AI models of child language. Child language databases are small, so ways to make corpora replicate are an important topic for future work.

## Declarations

**Acknowledgements.** The author thanks Brian MacWhinney, Leonid Spektor and Houjun Liu of the CLAN and TalkBank team for re-tagging the corpora and for answering questions about the tagging. CHILDES is supported by NICHD grant HD082736.

**Use of AI tools.** Use of AI tools. An AI assistant (Claude, Anthropic) was used, in accordance with academic standards and research-integrity principles, to support the search for relevant literature, code auditing, and language editing of this report. The author is responsible for the research questions, code, analyses, findings, interpretation, and manuscript. All AI-generated suggestions were critically reviewed, and the author takes full responsibility for the accuracy, content, and conclusions.

**Funding.** No specific funding was received.

**Conflicts of interest.** None declared.

**Ethics.** The study uses only existing, de-identified CHILDES data, shared under TalkBank's rules (Creative Commons licence CC BY-NC-SA 4.0; TalkBank, n.d.-b). No new data were collected, and no ethical review was sought. Transcripts were processed on the author's computer. AI tools were used with data storage for model training turned off, as TalkBank's ground rules ask (TalkBank, n.d.-b).

**Data availability.** The transcripts are freely available from CHILDES/TalkBank (https://talkbank.org) under CC BY-NC-SA 4.0 (TalkBank, n.d.-b). The corpus DOIs are: Manchester 10.21415/T54G6D, Wells 10.21415/T5T60K, Champaign 10.21415/RE7A-2P42, Gleason 10.21415/T5101R and Garvey 10.21415/T56W2N; for the test corpora, Belfast 10.21415/T5VG79, Howe 10.21415/T5BP4K, MPI-EVA-Manchester 10.21415/T5DW48 and Tommerdahl 10.21415/T51885. KIDEVAL's comparison database comes with CLAN. The result files hold children and files as codes; the key from codes to names is not shared.

**Code availability.** All code, including the R scripts and the two saved models, is available at https://github.com/emmaalkubaisi-star/childes-age-effects.

**Author contributions.** Emma Al Kubaisi is the sole author.

# Supplementary material

Supplementary material for "Do age effects in child language replicate across corpora?". Section numbers in the tables refer to the main text. All numbers come from the result files of the project code (Results folder). It has four parts: Supplement A, data, measures and software; Supplement B, RQ1; Supplement C, RQ2; and Supplement D, RQ3.

## Supplement A. Data, measures and software

### Corrected ages

**Table A1.** The six header ages that were corrected. Children are named by letters, not by their names in CHILDES. The program applies the corrections every time it reads the files; the files are not changed.

| Corpus | File | Age in the header | Corrected age | Where the corrected age comes from |
| --- | --- | --- | --- | --- |
| Champaign | 30P\13B.cha | 1;09 | 2;06 | The visit folder (30P = 30 months); the header was copied from the child's 21P file |
| Champaign | 36P\61B.cha | 2;01 | 3;00 | The visit folder (36P = 36 months); the child was already 2;01 at 24P and 2;09 at 33P |
| Manchester | Child A, 020730.cha | 2;08.29 | 2;07.30 | The file name (020730 = 2;07.30); the header age is older than the child's next file |
| Manchester | Child A, 020806.cha | 2;07.12 | 2;08.06 | The file name, which equals the recording date minus the birth date; the header was copied from file 020712 |
| Garvey | Child B, second child of a file | 3;00 | 3;03 | The child's other file, also given on the corpus page; the header age is the other child's age |
| Garvey | Child C, second child of a file | 5;01 | 5;02 | The child's other file, also given on the corpus page; the header age is the other child's age |

Age in months is years × 12 + months + days / 30.4375. Ages were compared with a second source where a corpus has one: the visit folder in Champaign (flagged when more than 2 months apart), the file name in Manchester and Wells (more than half a month), and the child's other file in Garvey, whose pairs were recorded on one visit (Garvey & Hogan, 1973; Garvey, 1979). Gleason has no second source. One more Garvey child has two ages (5;00 and 5;01); both were kept, because it is not known which is right.

### Morphological tagging

The code that CLAN and Batchalign use to assign %mor tags was reviewed in close contact with the CLAN team (B. MacWhinney, L. Spektor and H. Liu, personal communications, September 5–October 16, 2026). The CLAN team re-tagged the five corpora with Batchalign build 8e6fa18, which assigns the tags with the Stanza tagger, version 1.12.2. One Gleason file was tagged separately with the same Stanza version and settings. The tagging comment of every file was checked, test files with known answers passed, and the tags were checked by hand in five files. Known tagging patterns that affect the measures are handled in the counting rules (Table A2).

### Counting rules of the measures

All measures are counted from the %mor tier of the usable utterances (section 2.3), by the study's own program, with the rules in Table A2. A word is a word on %mor: fillers, sounds, word fragments and omitted words are not words. Retraced words ([/], [//]) have no %mor tag and do not count; repeated words and utterances that are not marked count; they are 0.3% to 1.7% of all words, depending on the corpus. The eight forms are uses per 100 words: all uses of the form in the sample ÷ all words in the sample × 100; a sample with fewer than 100 words has no value, as for NDW. When a child's two sessions are combined for Spearman, a form's rate is all the child's uses ÷ all the child's words × 100. An ending in brackets, as in dog(s), walk(ed), do(es) or go(ing), marks sounds the child did not say, and it does not count in any measure; an ending of which the child said a part, as in goin(g), counts.

**Table A2.** The counting rules of the ten measures, as written in the code (common/Measures.py and common/GrammaticalMeasures.py).

| Measure | How it is worked out | Counts | Does not count |
| --- | --- | --- | --- |
| MLU | Morphemes per utterance: all morphemes ÷ all usable utterances of the sample. | Each word counts 1. A regular ending adds 1 when the child says it: plural -s (dogs), past -ed (walked), 3rd person -s (runs), -ing (running, also goin(g)), -er and -est (bigger, biggest). 's, n't and 'll are words of their own (it's = 2, don't = 2). | Irregular forms add nothing: went, men, children, feet, better, more, is, has, does = 1 each; sheep = 1. An ending in brackets: dog(s), walk(ed), run(s), go(ing), big(ger) = 1 each. gonna (no -ing said). Nouns that end in -ing (thing). Endings such as -ly and -ness. |
| NDW | Different word roots in the first 100 words of the sample, words taken in order from all usable utterances. | Each root once: dog and dogs are one root, play and played are one, and play as a noun and as a verb is one. A clitic is a word of its own (it's = it + 's). | A sample with fewer than 100 words has no NDW. |
| Plural | Uses per 100 words. | Nouns and names tagged plural that the child says with -s (dogs, boxes; also mans, said for men), the same rule as the plural ending in MLU. | Irregular and zero plurals (men, feet, children, sheep). upstairs, downstairs (tagged plural, but not plurals). dog(s), where the -s is not said. |
| Possessive | Uses per 100 words. | The possessive 's: Mummy's, Daddy's, the dog's. | Possessive pronouns: my, mine, your, his (counted only in the possessive check). A possessive said without 's (Mummy shoe). The 's of it's or he's (= is or has). |
| Progressive | Uses per 100 words. | -ing participles that the child says with -ing, with or without be: (he is) running, being, going, going to + verb, goin(g). | gonna (no -ing said). go(ing), and goin written without the (g). Nouns that end in -ing (thing, ceiling, swing). -ing used as a noun (swimming is fun). |
| Past tense | Uses per 100 words. | Finite past forms, regular and irregular: walked, went, was, were, did, had. A regular past counts when the child said more than the root (walked, learnt). | Past participles: (have) broken, (was) taken, (has) walked. walk(ed), where the ending is not said, and he walk [: walked], where the child said walk. |
| 3rd person -s | Uses per 100 words. | Present verbs tagged 3rd person singular that the child says with -s: runs, goes, has, does, doesn't, hasn't, he's (= he has). | Forms of be (is, 's = is): they are copula or auxiliary. Bare forms: he run, he do, he don't. do(es), and do [: does], where the child said do. |
| Articles | Uses per 100 words. | a, an, the. | Other words before a noun: this, that, some, my. |
| Copula | Uses per 100 words. | be as the main verb, in any form (am, is, are, was, were, 's, 'm, 're): it is big, I'm happy, there is a dog, yes it is. Read from the grammatical relations on the %gra tier. | be helping another verb (is running, was taken): an auxiliary. be that the tagger marks as a false start. |
| Auxiliary | Uses per 100 words. | be helping another verb (is running, was taken); have (have eaten), do (do you want, don't) and the modals (can, will, would, could …), also alone (yes I do, I can). | be as the main verb (the copula). have as a main verb (I have a dog). wanna, gonna, gotta, hafta and similar (a verb + to). |

## Software

The analysis is one program written in Python for this study, with an object-oriented design. Each research question has its own main program, which can be run on its own. RQ3 saves its two trained networks, so its tests can be run again without training. Every research question writes an Excel file with the detailed results and a PDF file with plots of the findings.

The versions used were Python 3.14 (numpy 2.5.3, scipy 1.18.1, statsmodels 0.15.0, matplotlib 3.11.2, openpyxl 3.1.5, PyTorch 2.14.1) and R 4.6.1 (lme4 2.1.0, lmerTest 3.2.1, pbkrtest 0.5.5). KIDEVAL was run in CLAN version 30-Oct-2026. The networks were trained on a laptop graphics processor (NVIDIA GeForce RTX 5050). The code was checked with tests on simulated data with known answers and by independent code reviews.

## Supplement B. RQ1: age effects within each corpus

### Every test

**Table B1.** RQ1: every test (Results\RQ1_results.xlsx, sheet Correlations). r = Spearman rho (Gleason, Garvey; one row per child) or rmcorr r (Champaign, Manchester, Wells; every sample). 95% CI = of rho for Spearman, of the slope (change per month) for rmcorr. Sig. = significant after Benjamini–Hochberg over the 50 tests; "BH only" = not significant with Benjamini–Yekutieli.

| Corpus | Measure | Test | Children | Points | r | 95% CI | Slope per month | p | p(BH) | Sig. |
|---|---|---|---|---|---|---|---|---|---|---|
| Champaign | MLU | rmcorr | 44 | 252 | +0.89 | +0.120 to +0.147 | +0.134 | < 0.001 | < 0.001 | yes |
| Champaign | NDW | rmcorr | 44 | 239 | +0.53 | +0.511 to +0.947 | +0.727 | < 0.001 | < 0.001 | yes |
| Champaign | Plural | rmcorr | 44 | 239 | −0.19 | −0.148 to +0.001 | −0.073 | 0.054 | 0.079 | no |
| Champaign | Possessive | rmcorr | 44 | 239 | 0.00 | −0.010 to +0.010 | 0.000 | 0.986 | 0.986 | no |
| Champaign | Progressive | rmcorr | 44 | 239 | +0.45 | +0.040 to +0.076 | +0.058 | < 0.001 | < 0.001 | yes |
| Champaign | Past tense | rmcorr | 44 | 239 | +0.29 | +0.017 to +0.073 | +0.045 | 0.002 | 0.004 | yes |
| Champaign | 3rd person -s | rmcorr | 44 | 239 | +0.52 | +0.042 to +0.072 | +0.057 | < 0.001 | < 0.001 | yes |
| Champaign | Articles | rmcorr | 44 | 239 | +0.35 | +0.067 to +0.215 | +0.141 | < 0.001 | 0.002 | yes |
| Champaign | Copula | rmcorr | 44 | 239 | +0.65 | +0.207 to +0.276 | +0.242 | < 0.001 | < 0.001 | yes |
| Champaign | Auxiliary | rmcorr | 44 | 239 | +0.79 | +0.244 to +0.330 | +0.287 | < 0.001 | < 0.001 | yes |
| Garvey | MLU | Spearman | 47 | 47 | +0.58 | +0.33 to +0.75 | – | < 0.001 | < 0.001 | yes |
| Garvey | NDW | Spearman | 47 | 47 | +0.46 | +0.19 to +0.67 | – | 0.001 | 0.003 | yes |
| Garvey | Plural | Spearman | 47 | 47 | +0.35 | +0.06 to +0.58 | – | 0.017 | 0.030 | BH only |
| Garvey | Possessive | Spearman | 47 | 47 | +0.29 | −0.01 to +0.54 | – | 0.051 | 0.078 | no |
| Garvey | Progressive | Spearman | 47 | 47 | +0.31 | +0.02 to +0.55 | – | 0.033 | 0.0538 | no |
| Garvey | Past tense | Spearman | 47 | 47 | +0.44 | +0.17 to +0.66 | – | 0.002 | 0.004 | yes |
| Garvey | 3rd person -s | Spearman | 47 | 47 | −0.01 | −0.30 to +0.28 | – | 0.942 | 0.981 | no |
| Garvey | Articles | Spearman | 47 | 47 | +0.16 | −0.13 to +0.43 | – | 0.275 | 0.335 | no |
| Garvey | Copula | Spearman | 47 | 47 | −0.33 | −0.57 to −0.04 | – | 0.026 | 0.0456 | BH only |
| Garvey | Auxiliary | Spearman | 47 | 47 | +0.11 | −0.19 to +0.38 | – | 0.481 | 0.547 | no |
| Gleason | MLU | Spearman | 24 | 24 | +0.37 | −0.06 to +0.68 | – | 0.077 | 0.109 | no |
| Gleason | NDW | Spearman | 24 | 24 | +0.20 | −0.23 to +0.56 | – | 0.360 | 0.428 | no |
| Gleason | Plural | Spearman | 24 | 24 | +0.07 | −0.35 to +0.46 | – | 0.763 | 0.848 | no |
| Gleason | Possessive | Spearman | 24 | 24 | −0.27 | −0.61 to +0.15 | – | 0.194 | 0.243 | no |
| Gleason | Progressive | Spearman | 24 | 24 | −0.02 | −0.42 to +0.39 | – | 0.921 | 0.980 | no |
| Gleason | Past tense | Spearman | 24 | 24 | +0.33 | −0.09 to +0.66 | – | 0.112 | 0.147 | no |
| Gleason | 3rd person -s | Spearman | 24 | 24 | +0.35 | −0.08 to +0.67 | – | 0.098 | 0.136 | no |
| Gleason | Articles | Spearman | 24 | 24 | −0.05 | −0.44 to +0.36 | – | 0.817 | 0.888 | no |
| Gleason | Copula | Spearman | 24 | 24 | −0.17 | −0.54 to +0.25 | – | 0.415 | 0.482 | no |
| Gleason | Auxiliary | Spearman | 24 | 24 | +0.42 | +0.00 to +0.71 | – | 0.041 | 0.064 | no |
| Manchester | MLU | rmcorr | 12 | 408 | +0.89 | +0.125 to +0.157 | +0.140 | < 0.001 | 0.002 | yes |
| Manchester | NDW | rmcorr | 12 | 408 | +0.40 | +0.427 to +1.393 | +0.912 | 0.002 | 0.005 | yes |

| Corpus | Measure | Test | Children | Points | r | 95% CI | Slope per month | p | p(BH) | Sig. |
|---|---|---|---|---|---|---|---|---|---|---|
| Manchester | Plural | rmcorr | 12 | 408 | −0.20 | −0.152 to +0.024 | −0.061 | 0.157 | 0.201 | no |
| Manchester | Possessive | rmcorr | 12 | 408 | −0.28 | −0.090 to −0.005 | −0.047 | 0.030 | 0.0505 | no |
| Manchester | Progressive | rmcorr | 12 | 408 | +0.45 | +0.057 to +0.142 | +0.099 | 0.001 | 0.003 | yes |
| Manchester | Past tense | rmcorr | 12 | 408 | +0.56 | +0.088 to +0.168 | +0.129 | < 0.001 | 0.002 | yes |
| Manchester | 3rd person -s | rmcorr | 12 | 408 | +0.39 | +0.020 to +0.054 | +0.037 | < 0.001 | 0.002 | yes |
| Manchester | Articles | rmcorr | 12 | 408 | +0.36 | +0.082 to +0.233 | +0.157 | < 0.001 | 0.002 | yes |
| Manchester | Copula | rmcorr | 12 | 408 | +0.52 | +0.134 to +0.340 | +0.237 | < 0.001 | 0.002 | yes |
| Manchester | Auxiliary | rmcorr | 12 | 408 | +0.81 | +0.318 to +0.546 | +0.432 | < 0.001 | 0.002 | yes |
| Wells | MLU | rmcorr | 30 | 242 | +0.83 | +0.069 to +0.084 | +0.076 | < 0.001 | < 0.001 | yes |
| Wells | NDW | rmcorr | 30 | 220 | +0.27 | +0.048 to +0.369 | +0.208 | 0.012 | 0.022 | BH only |
| Wells | Plural | rmcorr | 30 | 220 | 0.00 | −0.020 to +0.020 | 0.000 | 0.983 | 0.986 | no |
| Wells | Possessive | rmcorr | 30 | 220 | −0.09 | −0.012 to +0.001 | −0.005 | 0.104 | 0.140 | no |
| Wells | Progressive | rmcorr | 30 | 220 | +0.36 | +0.021 to +0.052 | +0.037 | < 0.001 | < 0.001 | yes |
| Wells | Past tense | rmcorr | 30 | 220 | +0.49 | +0.048 to +0.072 | +0.060 | < 0.001 | < 0.001 | yes |
| Wells | 3rd person -s | rmcorr | 30 | 220 | +0.25 | +0.007 to +0.030 | +0.019 | 0.004 | 0.007 | yes |
| Wells | Articles | rmcorr | 30 | 220 | +0.37 | +0.036 to +0.094 | +0.065 | < 0.001 | < 0.001 | yes |
| Wells | Copula | rmcorr | 30 | 220 | +0.49 | +0.057 to +0.108 | +0.083 | < 0.001 | < 0.001 | yes |
| Wells | Auxiliary | rmcorr | 30 | 220 | +0.65 | +0.154 to +0.205 | +0.179 | < 0.001 | < 0.001 | yes |

r is shown with two decimals from the full value (as in Figure 2). Children = children in the test; Points = samples (rmcorr) or children (Spearman). The smallest possible bootstrap p is 0.0005 in Manchester (all 4,096 sign patterns) and 0.00001 in Champaign and Wells.

## Checks

Some checks were run besides the 50 tests. They are not part of the BH correction. They only test whether the main results hold. The 30 rmcorr tests were run again with a mixed model instead of rmcorr (fitted in R as in section 2.6). They were also run on two other scales: once with log age instead of age, to see whether growth slows down, and once with the square root of the rates, to see whether the scale of the rates changes the conclusions. In the Spearman corpora, Gleason's mother and father sessions were tested separately, and Garvey was tested by the partner's sex. Finally, the possessive 's was tested together with the possessive pronouns.

The checks support the main results. The bootstrap p-value was larger than rmcorr's own in 28 of 30 tests; with rmcorr's own p-value, three more falls would have been significant (the plural in Champaign and Manchester, the possessive in Manchester). The mixed model gave the same direction in all 30 tests and the same conclusion in 29 (not for Wells NDW: p(BH) 0.022 against 0.062). The square-root scale gave the same conclusion in all 24 tests of the forms. In Gleason no test was significant, so the mother and father sessions had no age effect to check. For MLU, both pointed the same way as the main result (rho +0.39 with the mother and +0.43 with the father). In Garvey, with only the sessions with a partner of the same sex (27 children), only MLU stayed significant, and the progressive became significant (rho +0.53). With the possessive pronouns added to the possessive 's, the count rose in Champaign (r +0.23, p(BH) 0.003), where the 's alone did not change.

# Supplement C. RQ2: replication between pairs of corpora

## The pairs and the numbers behind the verdicts

**Table C1.** The three pairs at their shared ages: children (samples) per half-year age band. The first and last band count only the samples inside the shared ages. Source: compare_children.xlsx, sheets RQ2 pairs and RQ2 pairs by age.

| Pair (shared ages) | Age band | First corpus | Children (samples) | Second corpus | Children (samples) |
|---|---|---|---|---|---|
| A (1;08–3;00) | 1;06+ | Manchester | 10 (39) | Wells | 21 (29) |
| | 2;00+ | | 12 (204) | | 28 (53) |
| | 2;06+ | | 12 (163) | | 29 (53) |
| | 3;00+ | | 1 (2) | | 16 (16) |
| | All | | 12 (408) | | 31 (151) |
| B (2;10–5;02) | 2;06+ | Gleason | 2 (2) | Garvey | 3 (4) |
| | 3;00+ | | 6 (10) | | 9 (17) |
| | 3;06+ | | 3 (5) | | 6 (11) |
| | 4;00+ | | 8 (14) | | 6 (10) |
| | 4;06+ | | 1 (2) | | 7 (14) |
| | 5;00+ | | 1 (2) | | 12 (20) |
| | All | | 18 (35) | | 43 (76) |
| C (1;09–3;00) | 1;06+ | Manchester | 10 (38) | Champaign | 38 (39) |
| | 2;00+ | | 12 (204) | | 44 (87) |
| | 2;06+ | | 12 (163) | | 44 (85) |
| | 3;00+ | | 1 (2) | | 30 (30) |
| | All | | 12 (407) | | 44 (241) |

**Table C2.** RQ2 read by the numbers: the gap between the two corpora's lines at the start, the midpoint and the end of the shared ages (second corpus minus first; in brackets, in months of the pair's own growth), and each corpus's own rate per month (first vs second; * = its 95% CI leaves out 0). "clear" = the 95% CI of the gap at the midpoint (the level difference) leaves out 0. Reading by the numbers = manual inspection of the gaps and rates, with no margin or test. Units: MLU in morphemes, NDW in words, the forms in uses per 100 words. Verdict at 0.2 SD and ±6 months: yes = replicated, no = not replicated, ? = inconclusive, 0 = no age effect.

| Pair | Measure | Start gap | Midpoint gap | Rate per month | End gap | Reading by the numbers | 0.2 SD | ±6 mo |
|---|---|---|---|---|---|---|---|---|
| A | MLU | +0.06 (+0.4 mo) | −0.10 (−0.7 mo) | 0.140* vs 0.120* | −0.25 (−1.9 mo) | Same | ? | ? |
| A | NDW | +8.47 (+15.3 mo) | +2.91 (+5.3 mo) | 0.908* vs 0.196 | −2.65 (−4.8 mo) | Different | no | no |
| A | Plural | −0.78 | −0.55 | −0.064 vs −0.034 | −0.31 | Unclear | 0 | 0 |
| A | Possessive | −0.39 | −0.07 | −0.047* vs −0.006 | +0.25 | Unclear | ? | ? |
| A | Progressive | −0.09 (−1.0 mo) | −0.19 (−2.1 mo) | 0.098* vs 0.085* | −0.29 (−3.2 mo) | Same | ? | ? |
| A | Past tense | +0.21 (+1.9 mo) | −0.09 (−0.9 mo) | 0.128* vs 0.090* | −0.39 (−3.6 mo) | Same | ? | ? |
| A | 3rd person -s | +0.30 (+11.2 mo) | +0.14 (+5.1 mo) | 0.037 vs 0.016 | −0.02 (−0.9 mo) | Unclear | 0 | 0 |
| A | Articles | −0.86 (−6.4 mo) | −1.17 (−8.7 mo), clear | 0.155* vs 0.115* | −1.48 (−11.0 mo) | Unclear | ? | ? |
| A | Copula | +0.95 (+5.7 mo) | −0.10 (−0.6 mo) | 0.235* vs 0.101* | −1.15 (−6.9 mo) | Different | ? | ? |
| A | Auxiliary | +2.05 (+5.6 mo) | +1.05 (+2.8 mo), clear | 0.432* vs 0.303* | +0.04 (+0.1 mo) | Different | ? | ? |
| B | MLU | +1.33 (+33.1 mo) | +1.84 (+45.5 mo), clear | 0.023 vs 0.058* | +2.34 (+57.9 mo) | Different | no | no |
| B | NDW | −5.49 (−56.2 mo) | −0.97 (−9.9 mo) | −0.062 vs 0.257* | +3.55 (+36.3 mo) | Unclear | ? | ? |

| Pair | Measure | Start gap | Midpoint gap | Rate per month | End gap | Reading by the numbers | 0.2 SD | ±6 mo |
|---|---|---|---|---|---|---|---|---|
| B | Plural | −0.41 (−21.0 mo) | −0.41 (−21.0 mo), clear | 0.020 vs 0.020* | −0.41 (−21.1 mo) | Unclear | ? | ? |
| B | Possessive | −0.05 (−49.2 mo) | +0.06 (+68.6 mo) | −0.003 vs 0.005 | +0.17 (+186.3 mo) | Unclear | 0 | 0 |
| B | Progressive | +0.17 (+25.1 mo) | +0.25 (+36.1 mo) | 0.004 vs 0.010 | +0.33 (+47.2 mo) | Unclear | 0 | 0 |
| B | Past tense | −0.51 (−19.9 mo) | +0.11 (+4.1 mo) | 0.004 vs 0.048* | +0.73 (+28.1 mo) | Unclear | ? | ? |
| B | 3rd person -s | −0.23 (−78.8 mo) | −0.40 (−136.6 mo), clear | 0.009 vs −0.003 | −0.57 (−194.3 mo) | Unclear | 0 | 0 |
| B | Articles | +0.33 (+8.2 mo) | −0.29 (−7.1 mo) | 0.062 vs 0.018 | −0.90 (−22.5 mo) | Unclear | 0 | 0 |
| B | Copula | +1.83 | +1.08, clear | 0.008 vs −0.044 | +0.34 | Unclear | 0 | 0 |
| B | Auxiliary | +0.44 | +0.54 | −0.005 vs 0.003 | +0.65 | Unclear | 0 | 0 |
| C | MLU | +0.06 (+0.4 mo) | +0.03 (+0.2 mo) | 0.140* vs 0.137* | +0.01 (0.0 mo) | Same | ? | yes |
| C | NDW | +3.16 (+3.8 mo) | +2.21 (+2.6 mo) | 0.902* vs 0.778* | +1.26 (+1.5 mo) | Same | ? | ? |
| C | Plural | +0.62 | +0.63 | −0.064 vs −0.062 | +0.65 | Unclear | 0 | 0 |
| C | Possessive | −0.71 | −0.36, clear | −0.047* vs −0.002 | −0.02 | Different | no | no |
| C | Progressive | −0.21 (−2.8 mo) | −0.58 (−7.9 mo), clear | 0.097* vs 0.049* | −0.95 (−13.0 mo) | Different | no | no |
| C | Past tense | +0.17 (+1.9 mo) | −0.43 (−4.8 mo), clear | 0.129* vs 0.051* | −1.04 (−11.5 mo) | Different | no | no |
| C | 3rd person -s | +0.02 (+0.4 mo) | +0.19 (+3.9 mo) | 0.037* vs 0.059* | +0.36 (+7.5 mo) | Same | ? | ? |
| C | Articles | −0.05 (−0.4 mo) | −0.10 (−0.6 mo) | 0.156* vs 0.150* | −0.14 (−0.9 mo) | Same | ? | ? |
| C | Copula | −0.36 (−1.5 mo) | −0.28 (−1.2 mo) | 0.234* vs 0.244* | −0.21 (−0.9 mo) | Same | ? | ? |
| C | Auxiliary | +0.93 (+2.7 mo) | −0.38 (−1.1 mo) | 0.432* vs 0.260* | −1.70 (−4.9 mo) | Different | no | no |

A measure whose two lines do not grow on average has no months. Pair A: Manchester vs Wells; pair B: Gleason vs Garvey; pair C: Manchester vs Champaign. Verdicts at 0.5 SD, 0.7 SD and ±3 months are in Figure 4.

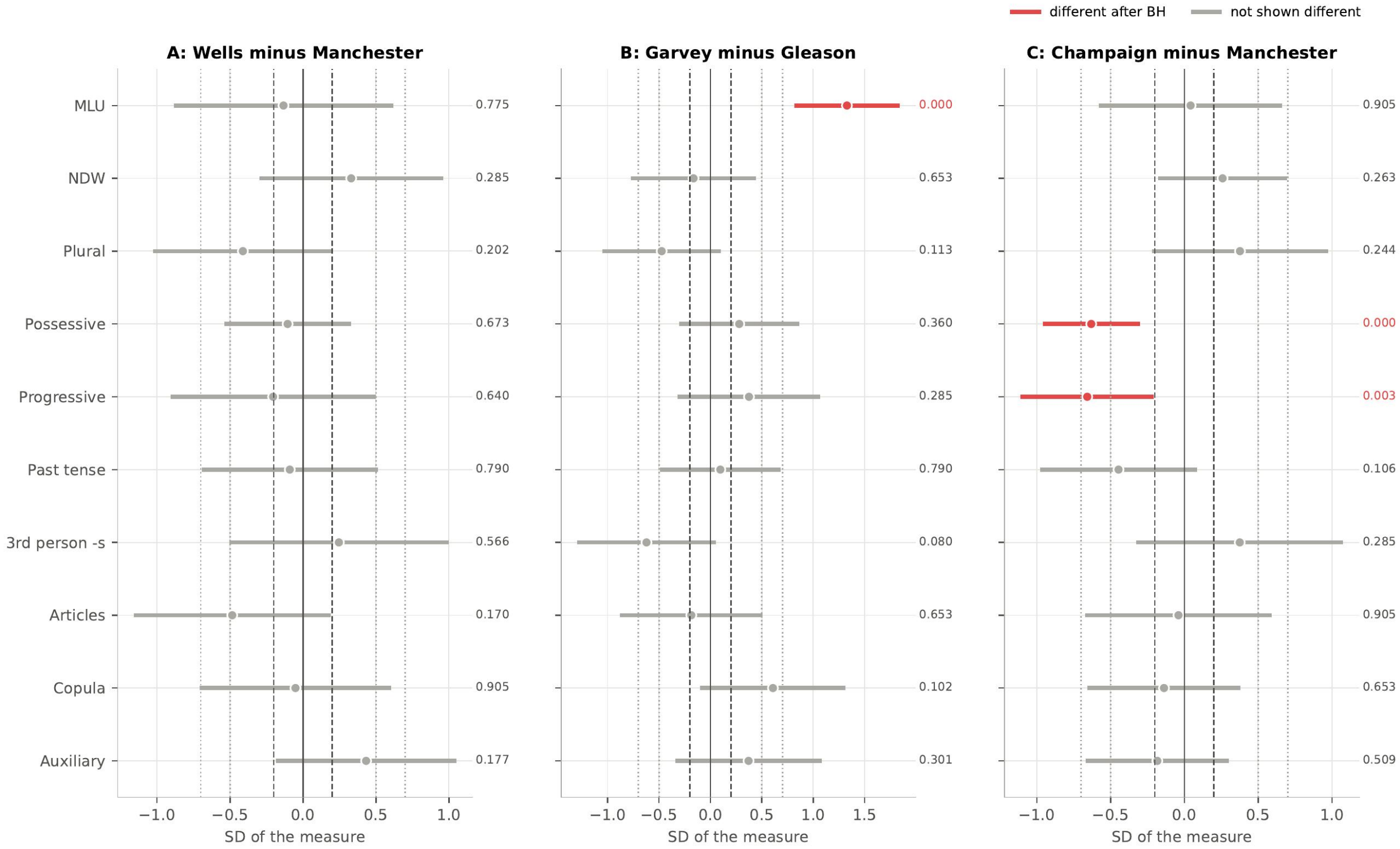

**Figure C1.** RQ2: differences in level at the midpoint of the shared ages (second corpus minus first, in SD of the measure), from the mixed model. Each line is the CI that agrees with the Benjamini–Hochberg correction (it leaves out 0 exactly when the difference is called different). Red: different after BH. Dashed lines: the planned margin $\pm 0.2$; dotted lines: $\pm 0.5$ and $\pm 0.7$. The number on the right is $p$(BH).

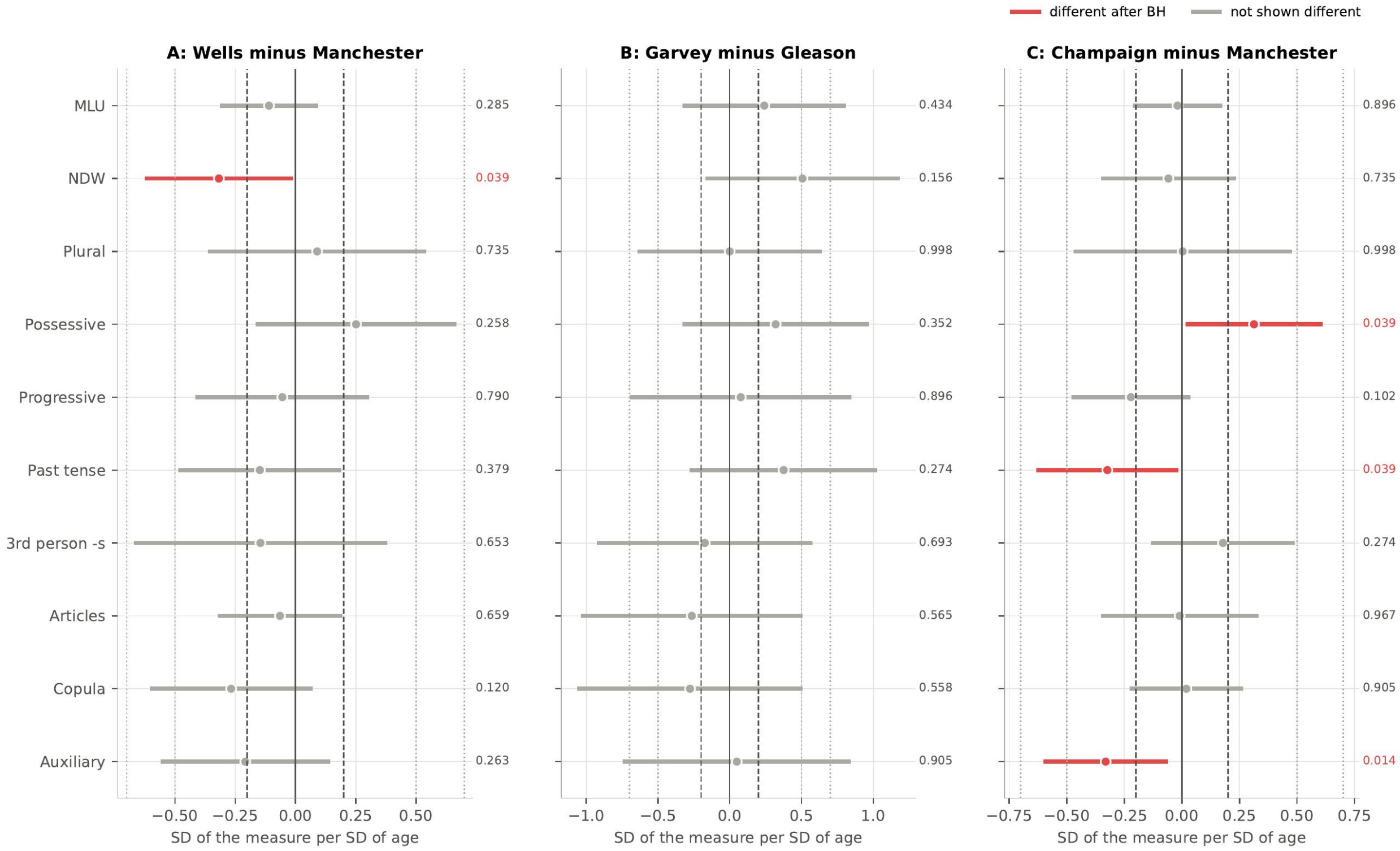

**Figure C2.** RQ2: differences in rate (SD of the measure per SD of age), drawn as in Figure C1.

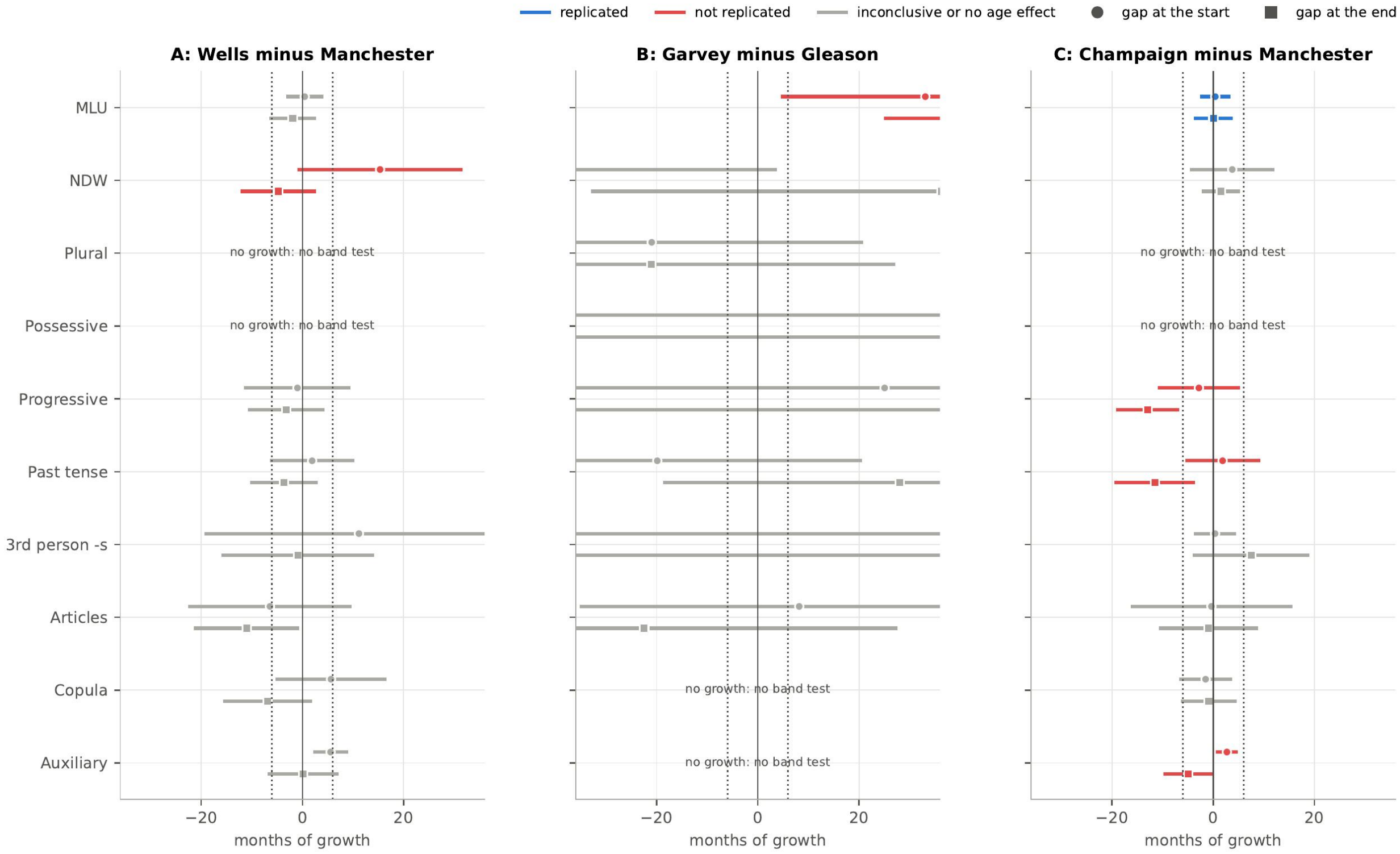

**Figure C3.** RQ2: the band test. The gap between the two corpora's lines at the start (circle) and at the end (square) of the shared ages, in months of the pair's own growth, with the CI that agrees with Benjamini–Hochberg over the 6-month band tests. Dotted lines: one band (±6 months).

## Reading by the numbers

When the start gap, the rates and the end gap (Table C2) were inspected manually, with no margin or verdict rule, 8 pairs and measures looked the same and 8 clearly differed. Of the 8 that looked the same, 7 were confirmed at 0.7 SD and 1 by the ±6-month band test, but none at 0.2 or 0.5 SD or by the ±3-month band test, because the CIs were too wide. In pair C, for example, the lines of the articles lie almost on top of each other (gap −0.4 months at the start), but the 90% CI of that gap runs from −10.7 to +10.0 months. Of the 8 that differed, only the copula in pair A was replicated, and only at 0.7 SD: its two lines cross near the midpoint, so the level there is close (−0.6 months of growth), and its rate difference lies inside this wide margin. At 0.7 SD, the margin was 6.0 to 11.4 months of growth for six of the nine measures that replicated: A progressive 7.2, past tense 6.6 and copula 8.3, and C NDW 7.1, articles 11.4 and copula 6.0.

## Checks

Six further checks test whether the verdicts depend on choices made in the main test. (1) A per-child comparison, in which each child counts once, asks whether the result depends on the mixed model. In pairs A and C, each child's own line was fitted, and the two corpora were compared with Welch's test. In pair B, where each child has only one level, there is one row per child and a regression with heteroscedasticity-consistent (HC3) standard errors (Long & Ervin, 2000). (2) To see whether the level verdicts depend on where the level is compared, the level was also compared at two other ages instead of the midpoint: the pooled mean age of all samples of both corpora, and the balanced mean age (the mean of the two corpora's own mean ages). (3) In pair B, the test was run again with one child left out at a time, to see whether a single child decides a result. (4) A simulation, with data made from each pair's real children and ages, checks that the mixed model calls differences significant at the right rate and that its CIs hold the true value. (5) The main test was run again with another small-sample method, Kenward–Roger instead of Satterthwaite standard errors and degrees of freedom (Kuznetsova et al., 2017, p. 4). (6) Two sensitivity runs changed the data: once with the short Wells samples used again, and once with the thinnest age bands at the ends and the RQ1 outliers left out.

The per-child comparison gave the same outcome as the mixed model for 55 of the 60 differences (in the other 5 it was inconclusive where the mixed model found a clear difference). Comparing the level at the pooled mean age or at the balanced mean age instead of the midpoint produced substantively equivalent results: the reference ages differed by less than one month, the estimated level differences by no more than 0.06 SD, and every verdict at every margin was the same. In pair B, with each of the 61 children left out in turn, 18 of the 20 differences kept their outcome at the planned margin in every run. The two others were level differences that became clearly different in a few runs: the 3rd person -s in 8 runs and the copula in 1. In the simulation all 96 checks passed: with no true difference, the mixed model called 1.2% to 5.8% of the differences different, and its 95% CI held the true value in 94.2% to 98.8% of the data sets. With Kenward–Roger instead of Satterthwaite, the standard errors were at most 0.3% larger, the same 7 of the 60 differences were clear, and 29 of the 30 verdicts were the same at every margin and in both band tests. The one change was pair B's plural, from inconclusive to no age effect: Garvey's own plural rate, clear only just with Satterthwaite ($p = 0.0499$), was no longer clear. In the sensitivity runs no verdict moved between replicated and not replicated. With the short Wells samples used again, Wells's MLU at the midpoint in pair A stayed 0.10 morphemes below Manchester's; without the thin end bands and the outliers, the number of replicated verdicts over all margins stayed at 10 (pair A's possessive at 0.7 SD was lost, pair C's copula by the ±6-month band test was gained), and pair B's MLU moved from not replicated to no age effect: its level gap stayed clear (1.55 SD), but at the narrower shared ages (3;00 to 4;04) neither corpus clearly changed with age.

## Supplement D. RQ3: development and evaluation of the norm models

### Model development and specification

**Training data.** The KIDEVAL database is the file engu_toyplay_db.cut of 1 July 2025. This is KIDEVAL's English UD toyplay database, the one to choose for transcripts tagged with Universal Dependencies (UD), as ours are (B. MacWhinney, personal communication, November 12, 2026). To make sure that this is the database behind KIDEVAL's norms, the program works out, from the file, the number of files and the mean and SD of MLU in each 6-month age band, and checks that they are the same as in KIDEVAL's own output. The database does not give the children's names, so for the cross-validation the file path stored in each record was used to tell the children apart (436 children). KIDEVAL's database does not contain transcripts, only a line of KIDEVAL's counts for each transcript. For the database files, MLU is the number of morphemes divided by the number of utterances used for MLU, both taken from engu_toyplay_db.cut.

**Table D1.** RQ3 development: training data and leave-one-child-out check of the chosen version (average of 10 networks). NLL per left-out sample, in morphemes (lower is better); MAE in morphemes. The straight line of MLU on age is the baseline. The two NLLs cannot be compared with each other, because the left-out samples differ.

| | mlu-replicate-ai | kideval-engu-toyplay-ai |
| --- | --- | --- |
| Training data | Pair C (Manchester, Champaign) at 1;09–3;00 | KIDEVAL's database at 21–36 months |
| Corpora; children; samples | 2; 56; 648 | 32; 436 (from file paths); 1,258 |
| Age, median (interquartile range), months | 28.8 (25.3–32.0) | 30.0 (26.8–32.3) |
| MLU, mean (SD) | 2.45 (0.73) | 3.02 (1.12) |
| Chosen version | A: 1 hidden layer × 2 neurons, 250 epochs | P: 2 hidden layers × 8 neurons, 250 epochs |
| NLL (straight line) | 0.815 (0.834) | 1.529 (1.544) |
| MAE (straight line) | 0.427 (0.433) | 0.788 (0.789) |
| Within 1 SD, before recalibration | 0.664 | 0.702 |
| SD factor | 1.035 | 1.108 |
| Within 1 SD, after recalibration (straight line) | 0.684 (0.671) | 0.751 (0.718) |

**Training details.** Age enters the network on the z scale of the training samples. The networks were trained with Adam at a learning rate of 0.01 and with full batches. Each version was trained from 10 random starts (seeds 1 to 10), and the 10 networks were averaged: mean of the means; variance = mean of the variances + variance of the means (Lakshminarayanan et al., 2017). The SD was recalibrated with one factor, $f = \sqrt{(\text{mean } z^2)}$ over the left-out samples, the value that minimises the NLL, and the final model's SD is multiplied by $f$. The chosen versions have 10 parameters (1×2) and 106 parameters (2×8). A single network of the chosen version varied over the 10 random starts (SD of its NLL 0.012 and 0.010); the average of the 10 fitted better than a single network (NLL 0.815 against 0.824, and 1.529 against 1.534; Table D2).

**Table D2.** The 18 versions of the network and the straight line, checked by leaving one child out at a time with 10 random starts (Results\RQ3_train_ai.xlsx, check sheets). Single network: mean (SD) over the 10 random starts. Average of 10: the ensemble that is used. Last row of each AI: the chosen version after the SD recalibration. Lower NLL is better; within 1 SD should be about 0.68.

| AI | Version | Hidden layers × neurons | Epochs | NLL, single network | NLL, average of 10 | MAE, average of 10 | Within 1 SD, average of 10 | Chosen |
|---|---|---|---|---|---|---|---|---|
| mlu-replicate-ai | A | 1 × 2 | 250 | 0.824 (0.012) | 0.815 | 0.427 | 0.664 | yes |
| mlu-replicate-ai | B | 1 × 2 | 500 | 0.823 (0.002) | 0.821 | 0.425 | 0.660 | |
| mlu-replicate-ai | C | 1 × 2 | 1,000 | 0.822 (0.002) | 0.822 | 0.425 | 0.664 | |
| mlu-replicate-ai | D | 1 × 4 | 250 | 0.821 (0.001) | 0.820 | 0.425 | 0.659 | |
| mlu-replicate-ai | E | 1 × 4 | 500 | 0.822 (0.001) | 0.821 | 0.425 | 0.656 | |
| mlu-replicate-ai | F | 1 × 4 | 1,000 | 0.823 (0.001) | 0.822 | 0.426 | 0.657 | |
| mlu-replicate-ai | G | 1 × 8 | 250 | 0.821 (0.002) | 0.821 | 0.425 | 0.660 | |
| mlu-replicate-ai | H | 1 × 8 | 500 | 0.823 (0.001) | 0.822 | 0.426 | 0.660 | |
| mlu-replicate-ai | I | 1 × 8 | 1,000 | 0.824 (0.001) | 0.824 | 0.426 | 0.657 | |
| mlu-replicate-ai | J | 2 × 2 | 250 | 0.825 (0.008) | 0.824 | 0.426 | 0.664 | |
| mlu-replicate-ai | K | 2 × 2 | 500 | 0.822 (0.002) | 0.821 | 0.425 | 0.662 | |
| mlu-replicate-ai | L | 2 × 2 | 1,000 | 0.822 (0.002) | 0.822 | 0.425 | 0.659 | |
| mlu-replicate-ai | M | 2 × 4 | 250 | 0.822 (0.001) | 0.822 | 0.426 | 0.656 | |
| mlu-replicate-ai | N | 2 × 4 | 500 | 0.823 (0.001) | 0.822 | 0.426 | 0.656 | |
| mlu-replicate-ai | O | 2 × 4 | 1,000 | 0.825 (0.002) | 0.824 | 0.426 | 0.659 | |
| mlu-replicate-ai | P | 2 × 8 | 250 | 0.822 (0.001) | 0.822 | 0.426 | 0.657 | |
| mlu-replicate-ai | Q | 2 × 8 | 500 | 0.824 (0.001) | 0.824 | 0.426 | 0.654 | |
| mlu-replicate-ai | R | 2 × 8 | 1,000 | 0.835 (0.006) | 0.832 | 0.427 | 0.657 | |
| mlu-replicate-ai | straight line | – | – | – | 0.834 | 0.433 | 0.671 | |
| mlu-replicate-ai | A, SD × 1.035 (used) | 1 × 2 | 250 | – | 0.814 | 0.427 | 0.684 | used |
| kideval-engu-toyplay-ai | A | 1 × 2 | 250 | 1.550 (0.006) | 1.546 | 0.792 | 0.711 | |
| kideval-engu-toyplay-ai | B | 1 × 2 | 500 | 1.545 (0.007) | 1.541 | 0.794 | 0.707 | |
| kideval-engu-toyplay-ai | C | 1 × 2 | 1,000 | 1.539 (0.005) | 1.536 | 0.794 | 0.706 | |
| kideval-engu-toyplay-ai | D | 1 × 4 | 250 | 1.540 (0.004) | 1.537 | 0.793 | 0.707 | |
| kideval-engu-toyplay-ai | E | 1 × 4 | 500 | 1.536 (0.003) | 1.533 | 0.792 | 0.710 | |
| kideval-engu-toyplay-ai | F | 1 × 4 | 1,000 | 1.540 (0.009) | 1.535 | 0.788 | 0.701 | |
| kideval-engu-toyplay-ai | G | 1 × 8 | 250 | 1.536 (0.003) | 1.534 | 0.793 | 0.710 | |
| kideval-engu-toyplay-ai | H | 1 × 8 | 500 | 1.537 (0.004) | 1.534 | 0.790 | 0.706 | |
| kideval-engu-toyplay-ai | I | 1 × 8 | 1,000 | 1.550 (0.005) | 1.548 | 0.788 | 0.701 | |
| kideval-engu-toyplay-ai | J | 2 × 2 | 250 | 1.543 (0.007) | 1.539 | 0.795 | 0.700 | |
| kideval-engu-toyplay-ai | K | 2 × 2 | 500 | 1.538 (0.006) | 1.533 | 0.794 | 0.705 | |
| kideval-engu-toyplay-ai | L | 2 × 2 | 1,000 | 1.538 (0.010) | 1.533 | 0.793 | 0.706 | |
| kideval-engu-toyplay-ai | M | 2 × 4 | 250 | 1.533 (0.005) | 1.530 | 0.792 | 0.707 | |
| kideval-engu-toyplay-ai | N | 2 × 4 | 500 | 1.535 (0.010) | 1.530 | 0.788 | 0.707 | |

| AI | Version | Hidden layers × neurons | Epochs | NLL, single network | NLL, average of 10 | MAE, average of 10 | Within 1 SD, average of 10 | Chosen |
|---|---|---|---|---|---|---|---|---|
| kideval-engu-toyplay-ai | O | 2 × 4 | 1,000 | 1.544 (0.024) | 1.532 | 0.783 | 0.705 | |
| kideval-engu-toyplay-ai | P | 2 × 8 | 250 | 1.534 (0.010) | 1.529 | 0.788 | 0.702 | yes |
| kideval-engu-toyplay-ai | Q | 2 × 8 | 500 | 1.542 (0.012) | 1.537 | 0.784 | 0.710 | |
| kideval-engu-toyplay-ai | R | 2 × 8 | 1,000 | 1.567 (0.030) | 1.541 | 0.784 | 0.696 | |
| kideval-engu-toyplay-ai | straight line | – | – | – | 1.544 | 0.789 | 0.718 | |
| kideval-engu-toyplay-ai | P, SD × 1.108 (used) | 2 × 8 | 250 | – | 1.518 | 0.788 | 0.751 | used |

**Table D3.** The training samples month by month (whole months as written). kideval-engu-toyplay-ai: KIDEVAL database files, children found from the file paths, mean and SD of MLU, and the four corpora with the most files (files, children, mean MLU). mlu-replicate-ai: pair C samples. Computed from Results\RQ3_train_ai.xlsx, sheets of the training data.

| Month | Database files (children) | Mean MLU (SD) | Corpora with the most files | Pair C samples (children) | Pair C mean MLU |
|---|---|---|---|---|---|
| 21 | 42 (32) | 2.34 (1.54) | McCune 6 (6, 1.68); Tardif 6 (6, 1.47); Feldman 5 (5, 1.46); MacWhinney 5 (1, 6.02) | 37 (34) | 1.50 |
| 22 | 54 (33) | 2.01 (0.82) | Ambrose 15 (15, 1.50); Sachs 12 (1, 1.93); Braunwald 8 (2, 2.07); McCune 6 (6, 1.73) | 12 (9) | 1.55 |
| 23 | 56 (28) | 2.46 (0.83) | Sachs 13 (1, 2.52); Braunwald 12 (2, 2.83); Nicholas 8 (8, 1.96); McCune 6 (6, 1.82) | 28 (11) | 1.71 |
| 24 | 45 (24) | 2.85 (1.37) | Sachs 6 (1, 2.32); Braunwald 5 (2, 2.76); Nelson 5 (1, 4.94); McCune 4 (4, 2.37) | 70 (52) | 1.80 |
| 25 | 51 (23) | 2.64 (0.91) | Braunwald 10 (2, 2.68); Sachs 7 (1, 2.41); Weist 5 (1, 2.67); Conti 4 (3, 1.66) | 39 (15) | 1.95 |
| 26 | 81 (35) | 2.77 (1.05) | Rondal 31 (16, 2.30); Demetras2 14 (3, 2.64); Braunwald 10 (1, 2.64); MacWhinney 4 (1, 6.38) | 36 (12) | 2.21 |
| 27 | 76 (46) | 2.61 (0.79) | Ambrose 17 (17, 2.33); Brown 10 (3, 2.11); Braunwald 8 (1, 2.58); Valian 6 (4, 2.82) | 71 (51) | 2.39 |
| 28 | 89 (48) | 2.79 (1.06) | Bates 28 (25, 2.13); Weist 11 (3, 3.47); Brown 8 (2, 1.88); Braunwald 6 (1, 2.44) | 39 (17) | 2.42 |
| 29 | 87 (45) | 3.15 (0.94) | Weist 12 (4, 3.38); Nicholas 11 (11, 2.85); Valian 10 (5, 3.40); Kuczaj 9 (1, 3.85) | 36 (12) | 2.71 |
| 30 | 275 (178) | 2.81 (0.76) | EllisWeismer 127 (69, 2.85); Morisset 71 (71, 2.40); Braunwald 8 (1, 2.77); Weist 8 (4, 3.89) | 65 (47) | 2.80 |
| 31 | 58 (28) | 3.62 (1.22) | Weist 9 (5, 4.19); Kuczaj 8 (1, 4.51); Brown 6 (2, 2.13); Demetras2 6 (1, 3.53) | 48 (21) | 2.85 |
| 32 | 69 (34) | 3.47 (1.04) | NewEngland 13 (13, 2.69); Weist 9 (5, 3.87); Kuczaj 8 (1, 4.94); Clark 6 (1, 3.66) | 33 (12) | 2.99 |
| 33 | 55 (18) | 3.90 (1.33) | Kuczaj 9 (1, 4.93); MacWhinney 9 (1, 5.25); Weist 9 (5, 4.24); Brown 7 (2, 2.22) | 63 (46) | 3.01 |
| 34 | 49 (15) | 4.00 (1.27) | MacWhinney 10 (1, 5.02); Kuczaj 9 (1, 4.67); Weist 9 (5, 4.10); Brown 7 (2, 2.55) | 30 (15) | 2.94 |
| 35 | 47 (21) | 3.60 (1.04) | Kuczaj 8 (1, 4.72); Brown 6 (2, 2.48); Nicholas 6 (6, 3.84); Sachs 6 (1, 2.85) | 9 (4) | 2.92 |
| 36 | 124 (98) | 3.56 (1.05) | Bohannon 27 (27, 3.10); Rescorla 21 (20, 3.59); Ambrose 18 (18, 3.15); Nicholas 14 (14, 3.47) | 32 (31) | 3.17 |

The jump follows the mix of corpora in the database (Table D3). At 30 months the database holds 275 files (22% of the training set), 198 of them from two studies that recorded many children at that age (EllisWeismer, typically developing group, and Morisset); the mean MLU of all 275 files is 2.81, about the same as pair C's (2.80). At 31 to 34 months each month has only 49 to 69 files from 15 to 34 children, many from a few children recorded many times with high MLUs (in the Kuczaj, MacWhinney and Weist corpora), and the mean MLU of the files jumps to 3.47 to 4.00. In pair C the mean rises evenly (2.80 at 30 months, 2.85 to 3.01 at 31 to 34). At 21 months, five files of one child with a mean MLU of 6.02 widen the SD of the files from 0.73 to 1.54, and with it the model's SD at 1;09.

**Table D4.** The three RQ3 norms month by month over the training ages: expected MLU (mean) and SD in morphemes (Results\RQ3_train_ai.xlsx, sheet Norms). The two AIs give a norm for any age inside 1;09–3;00; this table, read at the whole month, is enough to score a new sample by hand. Straight line = the least-squares line of MLU on age in the training samples of mlu-replicate-ai, with one SD.

| Age (months) | Age (y;mm) | mlu-replicate-ai mean | mlu-replicate-ai SD | kideval-engu-toyplay-ai mean | kideval-engu-toyplay-ai SD | kideval-table band | kideval-table mean | kideval-table SD | Straight line mean (SD 0.533) |
|---|---|---|---|---|---|---|---|---|---|
| 21 | 1;09 | 1.488 | 0.490 | 2.274 | 1.374 | 1;6-1;11 | 2.062 | 1.161 | 1.508 |
| 22 | 1;10 | 1.559 | 0.491 | 2.352 | 1.321 | 1;6-1;11 | 2.062 | 1.161 | 1.631 |
| 23 | 1;11 | 1.653 | 0.495 | 2.437 | 1.269 | 1;6-1;11 | 2.062 | 1.161 | 1.753 |
| 24 | 2;00 | 1.775 | 0.502 | 2.518 | 1.219 | 2;0-2;5 | 2.813 | 1.023 | 1.876 |
| 25 | 2;01 | 1.926 | 0.511 | 2.592 | 1.172 | 2;0-2;5 | 2.813 | 1.023 | 1.999 |
| 26 | 2;02 | 2.100 | 0.523 | 2.656 | 1.123 | 2;0-2;5 | 2.813 | 1.023 | 2.121 |
| 27 | 2;03 | 2.284 | 0.535 | 2.712 | 1.071 | 2;0-2;5 | 2.813 | 1.023 | 2.244 |
| 28 | 2;04 | 2.462 | 0.546 | 2.760 | 1.013 | 2;0-2;5 | 2.813 | 1.023 | 2.366 |
| 29 | 2;05 | 2.619 | 0.555 | 2.805 | 0.947 | 2;0-2;5 | 2.813 | 1.023 | 2.489 |
| 30 | 2;06 | 2.749 | 0.561 | 2.897 | 0.914 | 2;6-2;11 | 3.261 | 1.091 | 2.611 |
| 31 | 2;07 | 2.850 | 0.563 | 3.270 | 1.114 | 2;6-2;11 | 3.261 | 1.091 | 2.734 |
| 32 | 2;08 | 2.927 | 0.564 | 3.609 | 1.346 | 2;6-2;11 | 3.261 | 1.091 | 2.856 |
| 33 | 2;09 | 2.984 | 0.564 | 3.685 | 1.346 | 2;6-2;11 | 3.261 | 1.091 | 2.979 |
| 34 | 2;10 | 3.026 | 0.563 | 3.691 | 1.296 | 2;6-2;11 | 3.261 | 1.091 | 3.102 |
| 35 | 2;11 | 3.058 | 0.563 | 3.686 | 1.252 | 2;6-2;11 | 3.261 | 1.091 | 3.224 |
| 36 | 3;00 | 3.082 | 0.562 | 3.681 | 1.217 | 3;0-3;5 | 3.845 | 1.331 | 3.347 |

**Table D5.** The same-network check: each model also trained with the version the other model chose (1×2 = version A: 1 hidden layer × 2 neurons, 250 epochs; 2×8 = version P: 2 hidden layers × 8 neurons, 250 epochs; Results\RQ3_test_ai_synth.xlsx and Results\RQ3_test_ai_real.xlsx, sheets Same network). Same level: the share of the 656 synthetic children given the rule's level (brown-stages / miller-chapman-1981). Real test samples: in a different group with mlu-replicate-ai than with kideval-engu-toyplay-ai.

| Versions (mlu-replicate-ai, kideval-engu-toyplay-ai) | mlu-replicate-ai: same level | kideval-engu-toyplay-ai: same level | Real test samples in a different group |
|---|---|---|---|
| Each its own (1×2, 2×8) | 69% / 87% | 25% / 40% | 67 (15.9%) |
| Both 1×2 (1×2, 1×2) | 69% / 87% | 26% / 42% | 70 (16.6%) |
| Both 2×8 (2×8, 2×8) | 70% / 85% | 25% / 40% | 70 (16.6%) |

## Synthetic children

*brown-stages compares the Brown stage of the MLU with the stage expected at that age (Miller & Chapman, 1981, Table 6, p. 160): the same stage is typical, one stage off is low or high, two or more is very low or very high. Only stages I, II, III and Early IV, the ones expected at 1;09 to 3;00, are tested. miller-chapman-1981 gives the expected mean, −0.548 + 0.103 × age in months (Miller & Chapman, 1981, equation 1, p. 156), and SD, −0.0446 + 0.0205 × age (Miller &*

*Chapman, 1981, Table 3, note b, p. 158), with the five levels of the norms. The balanced share is balanced accuracy, here over five levels instead of two classes (Brodersen et al., 2010, p. 3122). Cohen's kappa, the usual measure of agreement, was not used: it corrects for chance by how often each level occurs, and here that is set by the grid, not by real children.*

## Test corpora and results per corpus

**Test files.** The files of the test corpora had to be transcribed by hand, have one target child, be tagged in the same Batchalign run as the training corpora, lie inside the training ages (1;09 to 3;00 in whole months), and be in neither training set (checked against KIDEVAL's database by file name, corpus, age and sex). The study's program applies these rules in a fixed order, so the choice can be repeated (Table D6).

**Table D6.** The rules that remove a test file, in the order the program (init/Init_TestCorporaCheck.py) applies them. A removed file is moved out with its first reason, so the next run removes nothing.

| Order | Reason | What it means |
| --- | --- | --- |
| 1 | Could not be read | The file cannot be opened |
| 2 | Machine transcript | A header comment says the file was made by speech recognition, which mixes child and adult speech |
| 3 | No target child | No @ID line marks a Target_Child |
| 4 | More than one target child | RQ3 keeps one sample per file |
| 5 | No age | The target child's @ID line has no age |
| 6 | Outside the training ages | Younger than 1;09 or older than 3;00 (whole months as written) |
| 7 | Fewer than 50 usable utterances | Too short for a reliable MLU (the RQ1 rule) |
| 8 | Tagged in another run | The %mor tier was made by another Batchalign run |
| 9 | No tagging comment | No header comment says how the %mor tier was made |
| 10 | In KIDEVAL's database | kideval-engu-toyplay-ai was trained on this file |

Choices made by hand: in Belfast, the children first recorded after 3;00; in Howe, the first visit (1;07); and in Tommerdahl, the children older than 3;00. In MPI-EVA-Manchester, the corpus page describes four children; only the two recorded from 2;0 are in the test data (the other two were recorded from 3;0, the last month of the training ages). Corpora looked at but not used: Nicholas typically developing (all files in KIDEVAL's database), NewmanRatner (3 usable files at 24 months), Bohannon (ages cannot be trusted), Sawyer and Evans (classroom groups and older children), Nelson (one child alone in the crib) and Hooshyar (typical files machine-transcribed). Distribution of the test data: samples aged 24.0 to 36.99 months (median 30.2), MLU mean 2.59 (SD 0.60). Compare Table D1 for the training data.

**Table D7.** Samples in a different group, for the three comparisons, per test corpus (Results\RQ3_test_ai_real.xlsx, sheet Result). Other data, same method: the two AIs. Same data, other method: kideval-engu-toyplay-ai against kideval-table.

| Test corpus (samples) | mlu-replicate-ai vs kideval-engu-toyplay-ai (other data) | kideval-engu-toyplay-ai vs kideval-table (other method) | mlu-replicate-ai vs kideval-table |
| --- | --- | --- | --- |
| Belfast (24) | 10 (41.7%) | 7 (29.2%) | 14 (58.3%) |
| Howe (16) | 3 (18.8%) | 7 (43.8%) | 10 (62.5%) |
| MPI-EVA-Manchester (362) | 42 (11.6%) | 40 (11.0%) | 74 (20.4%) |
| Tommerdahl (20) | 12 (60.0%) | 5 (25.0%) | 12 (60.0%) |
| All (422) | 67 (15.9%) | 59 (14.0%) | 110 (26.1%) |

**Table D8.** The levels per test corpus: how many samples each norm puts very low (below −2), low (−2 to −1), typical (−1 to +1), high (+1 to +2) and very high (above +2) (Results\RQ3_test_ai_real.xlsx, sheet Groups). Each cell: very low / low / typical / high / very high.

| Test corpus | Samples | mlu-replicate-ai | kideval-engu-toyplay-ai | kideval-table |
| --- | --- | --- | --- | --- |
| Belfast | 24 | 0 / 1 / 13 / 4 / 6 | 0 / 1 / 22 / 1 / 0 | 0 / 3 / 19 / 2 / 0 |
| Howe | 16 | 0 / 2 / 11 / 3 / 0 | 0 / 2 / 14 / 0 / 0 | 0 / 9 / 7 / 0 / 0 |
| MPI-EVA-Manchester | 362 | 1 / 43 / 286 / 31 / 1 | 0 / 35 / 327 / 0 / 0 | 0 / 49 / 313 / 0 / 0 |
| Tommerdahl | 20 | 0 / 0 / 8 / 5 / 7 | 0 / 0 / 15 / 5 / 0 | 0 / 0 / 16 / 4 / 0 |
| All | 422 | 1 / 46 / 318 / 43 / 14 | 0 / 38 / 378 / 6 / 0 | 0 / 61 / 355 / 6 / 0 |

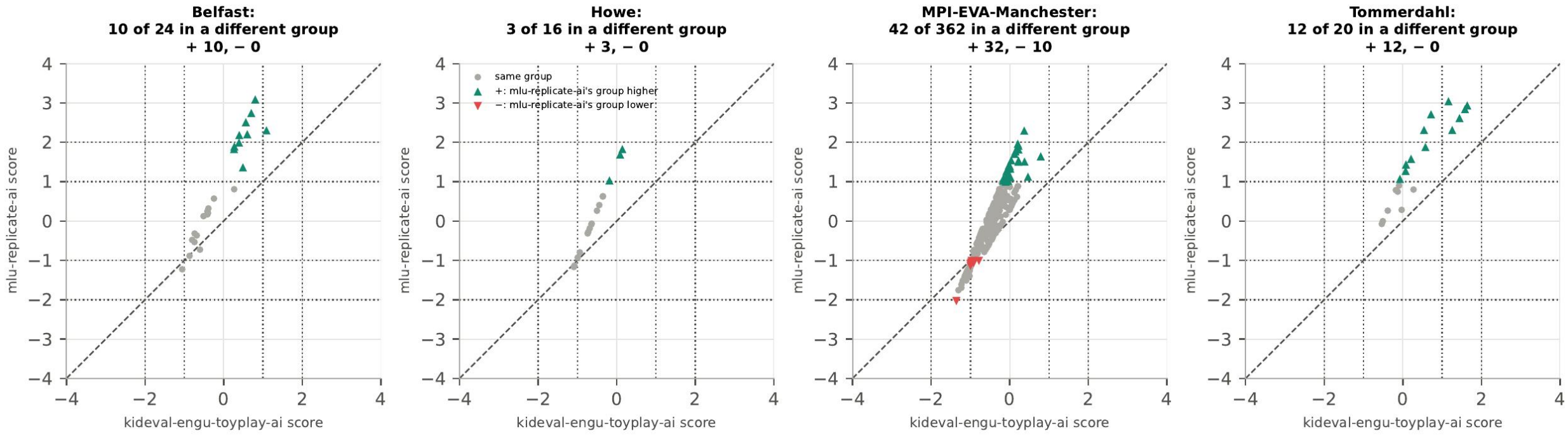

**Figure D1.** RQ3: each test sample's score with kideval-engu-toyplay-ai (across) against its score with mlu-replicate-ai (up). Dashed line: the same score with both. Dotted lines at −2, −1, +1 and +2 mark the five groups.